\pdfoutput=1
\documentclass{article}
\usepackage[top=2.75cm, bottom=2.5cm, left=2.5cm, right=2.5cm,
                columnsep=0.65cm]{geometry}
\usepackage{microtype}
\usepackage{placeins}
\usepackage{setspace}
\usepackage{parskip}
\usepackage{etoolbox}
\usepackage{graphicx}
\usepackage{xcolor}
\usepackage{fancyhdr}
\usepackage{titlesec}
\usepackage{caption}
\usepackage{subcaption}
\usepackage{booktabs}
\usepackage{enumitem}
\usepackage{longtable}
\usepackage[most]{tcolorbox}
\usepackage{environ}
\usepackage{lmodern}
\usepackage[T1]{fontenc}
\usepackage{helvet}
\usepackage[numbers,sort&compress]{natbib}
\usepackage{hyperref}
\usepackage{cleveref}

\makeatletter
\definecolor{tcblue}{HTML}{296AEF}   
\definecolor{tclight}{HTML}{8ED2FF}  
\definecolor{tcorange}{HTML}{FFA600} 
\definecolor{tcgrey}{HTML}{333333}   
\definecolor{tcrule}{HTML}{D7DEE8}

\hypersetup{
  colorlinks=true,
  linkcolor=tcblue,
  citecolor=tcblue,
  urlcolor=tcblue,
  breaklinks=true,
}

\titleformat{\section}
  {\sffamily\bfseries\large\color{tcblue}}{\thesection}{0.7em}{}
\titleformat{\subsection}
  {\sffamily\bfseries\normalsize\color{tcgrey}}{\thesubsection}{0.6em}{}
\titleformat{\subsubsection}
  {\sffamily\bfseries\small\color{tcgrey}}{\thesubsubsection}{0.6em}{}
\titlespacing*{\section}{0pt}{1.6ex plus .6ex minus .2ex}{0.9ex plus .2ex}
\titlespacing*{\subsection}{0pt}{1.3ex plus .5ex minus .2ex}{0.7ex plus .2ex}

\newcommand{\@reportaffil}{}
\newcommand{\affiliation}[1]{\renewcommand{\@reportaffil}{#1}}
\newcommand{\@reportabstract}{}
\renewcommand{\abstract}[1]{\renewcommand{\@reportabstract}{#1}}
\newcommand{\@reportversion}{}
\newcommand{\version}[1]{\renewcommand{\@reportversion}{#1}}
\newcommand{\@reportcorr}{}
\newcommand{\correspondence}[1]{\renewcommand{\@reportcorr}{#1}}

\fancypagestyle{bodystyle}{%
  \fancyhf{}%
  \fancyhead[L]{\small\sffamily\color{tcgrey}\@title}%
  \fancyhead[R]{\small\sffamily\color{tcgrey}Technical Report}%
  \fancyfoot[C]{\small\sffamily\thepage}%
}

\newcommand{\beginappendix}{%
  \appendix
  \titleformat{\section}
    {\sffamily\bfseries\large\color{tcblue}}{Appendix~\thesection}{0.7em}{}%
}

\makeatother

\usepackage{needspace}
\newcommand{\plannerbackbone}{Qwen3.8-27B\xspace}
\newcommand{\planteachers}{Gemini~3.1~Pro, Luna~6.0 and GLM-5.3}
\newcommand{\imagebackend}{HY-Image 3.5\xspace}
\newcommand{\rewardbackbone}{Qwen3-VL-8B-Thinking\xspace}
\usepackage{amsmath,amsfonts,amssymb}
\usepackage{multirow}
\usepackage{tabularx}
\usepackage{threeparttable}
\usepackage{siunitx}
\usepackage{xspace}
\usepackage{tikz}
\usetikzlibrary{arrows.meta,positioning,calc,fit,backgrounds}
\newcommand{\sysname}{\mbox{AdMuse Image}\xspace}

\title{\sysname{}: Image Ads Agent with Dual-Loop Optimisation}
\hypersetup{pdftitle={\sysname{}: Image Ads Agent with Dual-Loop Optimisation},pdfauthor={Xinru Zhang, Wenzhe Zhao, Shiyu Tian, Hanqian Wu, Tianyu Chang, Zining Chen, Hang Chen, Zixin Ding, Xiaojian Li, Zhiyuan Zhao, Tong Guo, Peng Shi, Shanshan Li, Qinyu Yang, Rongwei Quan, Yafeng Ma, Jinxiang Lai, Ming Yi, Jiajin He, Qinglin Lu}}
\author{Xinru Zhang, Wenzhe Zhao, Shiyu Tian, Hanqian Wu, Tianyu Chang, Zining Chen, Hang Chen, Zixin Ding, Xiaojian Li, Zhiyuan Zhao, Tong Guo, Peng Shi, Shanshan Li, Qinyu Yang, Rongwei Quan, Yafeng Ma, Jinxiang Lai, Ming Yi, Jiajin He, Qinglin Lu}
\affiliation{Image Agent, Tencent Ads (AMS), Tencent Inc.}
\date{December 2026}
\correspondence{}

\newcommand{\systempassgap}{5.73}
\newcommand{\systemnet}{61.15\%}
\newcommand{\basepass}{74.68\%}
\newcommand{\grpopass}{86.36\%}
\newcommand{\passgap}{11.69}
\newcommand{\grponet}{58.44\%}
\newcommand{\liveCTRlift}{5.56\%}

\newcommand{\onlineResult}{After two months of dual-loop iteration, a two-week live traffic comparison showed that \sysname{} achieved a relative CTR lift of \liveCTRlift{} over advertiser-created nine-grid ads for the same campaigns.}
\abstract{%
Merchants often supply only one usable product photo, yet ad platforms
demand tailored creatives across placements---most demandingly, WeChat
Moments nine-grid ads, where nine square panels must succeed both as a
cohesive thumbnail and as inspectable close-ups. We present \sysname{},
a multi-placement image advertising agent evaluated primarily on retail
nine-grid ads. Keeping the image generator frozen, \sysname{} separates
grounded product facts from renderable references, retrieves proven
layout templates, jointly plans all nine panels, and validates every
view and claim before rendering. Two coupled feedback loops drive
continuous improvement across distinct timescales: a daily outer loop
refreshes the creative library from live delivery logs without
retraining, while an inner loop trains a self-hosted \plannerbackbone{}
planner via SFT, Critic-gated DPO and online GRPO using a Quality Critic
and a unified CTR reward model on rendered grids. Offline against the
frontier-API production baseline, \sysname{} raises Critic pass rate by
\systempassgap\,pp with a \systemnet{} CTR net win rate. \onlineResult%
}

\newcommand{\keypoint}[1]{\par\noindent{\color{black}\bfseries #1}\par\nobreak}
\begin{document}
\makeatletter
  \thispagestyle{plain}%
  \begingroup
  \setlength{\parskip}{0pt}%
  \vspace*{-62bp}%
  \definecolor{adTop}{HTML}{FFF3F1}
\definecolor{adMid}{HTML}{FCF8FB}
\definecolor{adBot}{HTML}{F4EAFE}
\definecolor{adLeft}{HTML}{EF4C4F}
\definecolor{adCentre}{HTML}{FF147C}
\definecolor{adRight}{HTML}{BF19FF}
\definecolor{adInk}{HTML}{1C1524}
\definecolor{adGrey}{HTML}{393442}

\begingroup
\vspace{-12bp}%
\setlength{\parskip}{0pt}\setlength{\parindent}{0pt}
\noindent\resizebox{\linewidth}{!}{%
\begin{tikzpicture}[x=1bp,y=-1bp,inner sep=0pt,outer sep=0pt]
\path[use as bounding box] (0,0) rectangle (470,157);
\begin{scope}
\clip[rounded corners=8bp] (0,0) rectangle (470,157);
\shade[top color=adTop,middle color=adMid,bottom color=adBot,shading angle=22] (-1,-1) rectangle (471,158);
\foreach \r in {67,84,101,118,135}{
  \draw[adRight!11!adBot,line width=0.48bp] (503,-49) circle[radius=\r bp];
  \draw[adLeft!12!adTop,line width=0.48bp] (-38,204) circle[radius=\r bp];
}
\shade[left color=adLeft,middle color=adCentre,right color=adRight] (0,0) rectangle (470,1.85);
\end{scope}
\definecolor{adContact}{HTML}{64429D}
\newcommand{\adEnvelope}{\tikz[baseline=0pt,x=1bp,y=1bp]{%
\draw[adContact,line width=.64bp,rounded corners=.55bp] (0,0) rectangle (7.2,4.9);
\draw[adContact,line width=.62bp,line join=round] (.18,4.65)--(3.6,2.12)--(7.02,4.65);}}
\newcommand{\adCorresponding}[2]{%
  \href{mailto:#2}{\textcolor{adInk}{#1}\kern1bp\raisebox{3bp}[0pt][0pt]{\adEnvelope}}}
\definecolor{adWordmarkInk}{HTML}{14141C}
\node[anchor=base,text=adWordmarkInk] at (235,28.55) {%
  \sffamily\bfseries\fontsize{20.5609bp}{23bp}\selectfont
  \raisebox{-7.8744bp}{\includegraphics[height=30.4bp]{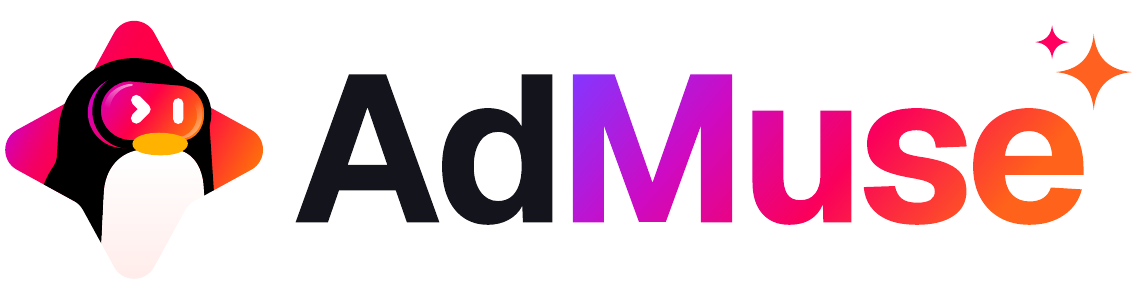}}\hspace{2.0bp}Image};
\node[text=adInk] at (235,46.7) {\sffamily\bfseries\fontsize{16.6bp}{19bp}\selectfont Image Ads Agent with Dual-Loop Optimisation};
\node[anchor=base,text=adInk] at (235,69){\sffamily\fontsize{10.3bp}{13bp}\selectfont Xinru Zhang\kern1.7bp\href{https://orcid.org/0000-0001-7605-2913}{\raisebox{-.75bp}{\includegraphics[height=9bp]{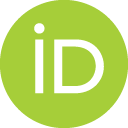}}}\kern.65bp,\hspace{.46em}Wenzhe Zhao,\hspace{.46em}Shiyu Tian,\hspace{.46em}Hanqian Wu,\hspace{.46em}Tianyu Chang,\hspace{.46em}Zining Chen};
\node[anchor=base,text=adInk] at (235,82.6){\sffamily\fontsize{10.3bp}{13bp}\selectfont Hang Chen,\hspace{.46em}Zixin Ding,\hspace{.46em}Xiaojian Li,\hspace{.46em}Zhiyuan Zhao,\hspace{.46em}Tong Guo,\hspace{.46em}Peng Shi,\hspace{.46em}Shanshan Li};
\node[anchor=base,text=adInk] at (235,96.2){\sffamily\fontsize{10.3bp}{13bp}\selectfont Qinyu Yang,\hspace{.46em}Rongwei Quan,\hspace{.46em}Yafeng Ma,\hspace{.46em}Jinxiang Lai,\hspace{.46em}Ming Yi,\hspace{.46em}\adCorresponding{Jiajin He}{judginhe@tencent.com},\hspace{.46em}\adCorresponding{Qinglin Lu}{qinglinlu@tencent.com}};
\node[text=adGrey] at (235,111) {\sffamily\fontsize{8.5bp}{10bp}\selectfont \@reportaffil\enspace\textcolor{adContact!45!white}{\textbar}\enspace\raisebox{.5bp}{\adEnvelope}\hspace{3bp}Corresponding authors\enspace\textcolor{adContact!45!white}{\textbar}\enspace\@date};
\definecolor{adLinkInk}{HTML}{514B57}
\node at (235,138.5) {\sffamily\fontsize{9bp}{11bp}\selectfont
  \href{https://tencent.github.io/Admuse/}{\textcolor{adLinkInk}{\rule[-3bp]{0pt}{13bp}%
  \raisebox{-1.3bp}{\includegraphics[height=8.5bp]{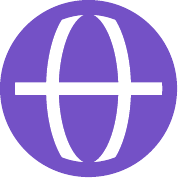}}\hspace{2.7bp}Website}}%
  \hspace{13bp}%
  \href{https://github.com/Tencent/Admuse}{\textcolor{adLinkInk}{\rule[-3bp]{0pt}{13bp}%
  \raisebox{-1.3bp}{\includegraphics[height=8.5bp]{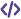}}\hspace{2.7bp}GitHub}}%
  \hspace{13bp}%
  \href{https://admuse.qq.com/}{\textcolor{adLinkInk}{\rule[-3bp]{0pt}{13bp}%
  \raisebox{-1.3bp}{\includegraphics[height=8.5bp]{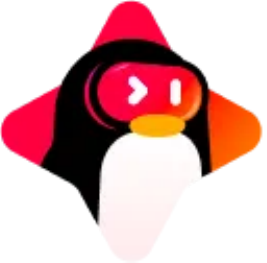}}\hspace{2.7bp}AdMuse}}};
\draw[adGrey!20!white,line width=.5bp] (69,121) -- (401,121);
\node at (66,138.5) {\includegraphics[height=29.7bp]{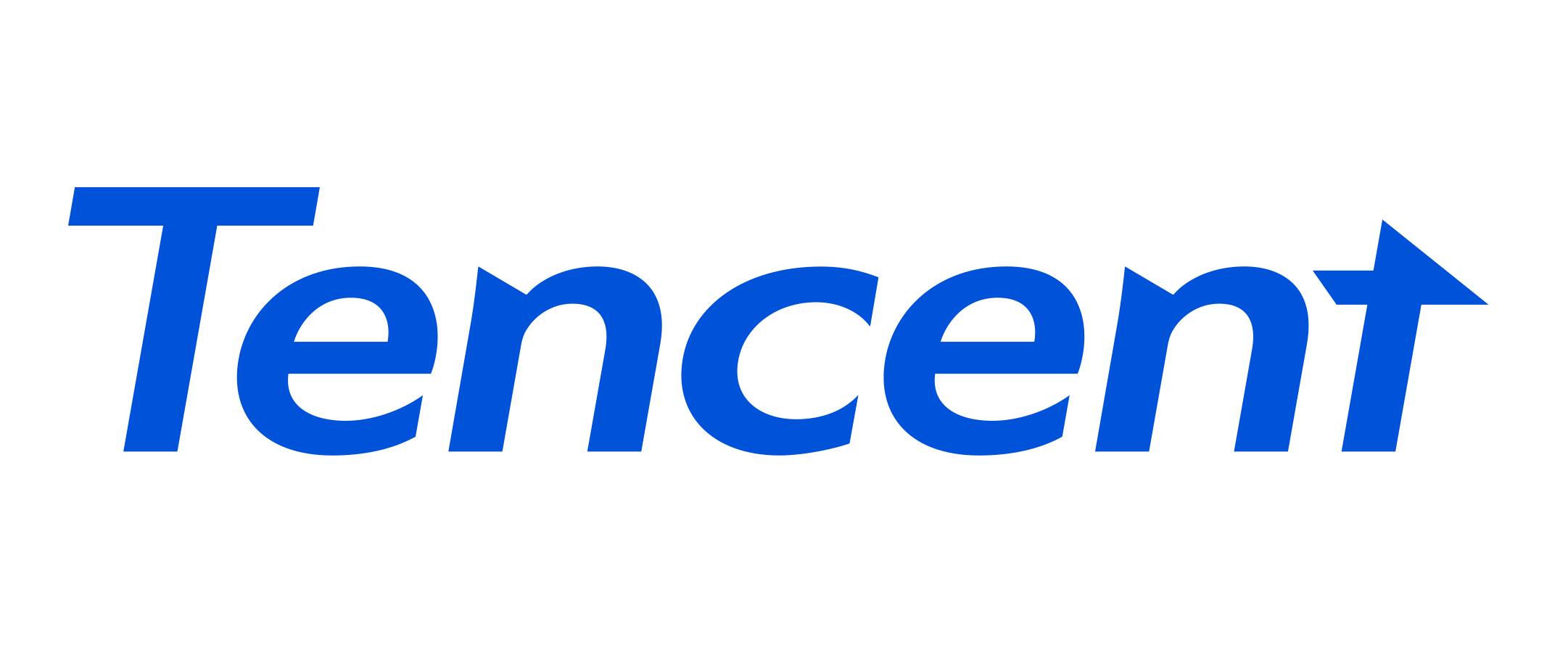}};
\node at (404,138.5) {\includegraphics[height=32.4bp]{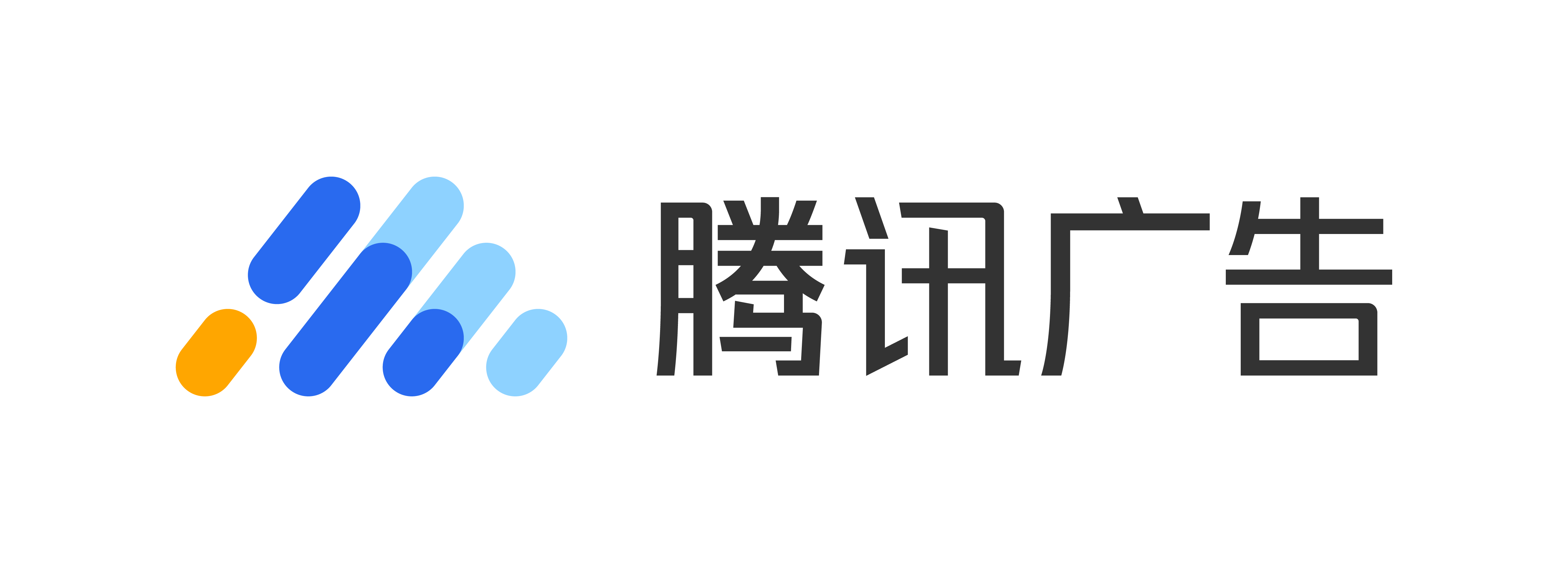}};
\end{tikzpicture}}\par
\endgroup
  \ifdefempty{\@reportabstract}{}{%
    \vspace{4.2mm}
    \begin{tcolorbox}[enhanced,colback=white,colframe=tcblue!72,
        boxrule=.65pt,arc=2mm,boxsep=0pt,left=3mm,right=3mm,
        top=2mm,bottom=2mm,before skip=0pt,after skip=0pt]
      {\normalfont\small\color{tcgrey}%
       \textbf{\textcolor{tcblue}{Abstract}}\enspace\@reportabstract\par}
    \end{tcolorbox}}
  \endgroup
  \vspace{4mm}
\makeatother
\setlength{\parskip}{5pt plus 1pt minus .5pt}
\par
\noindent\begin{minipage}{\linewidth}
\captionsetup{type=figure,skip=6pt,labelfont={bf,sf,color=tcgrey}}
\centering
\includegraphics[width=\linewidth]{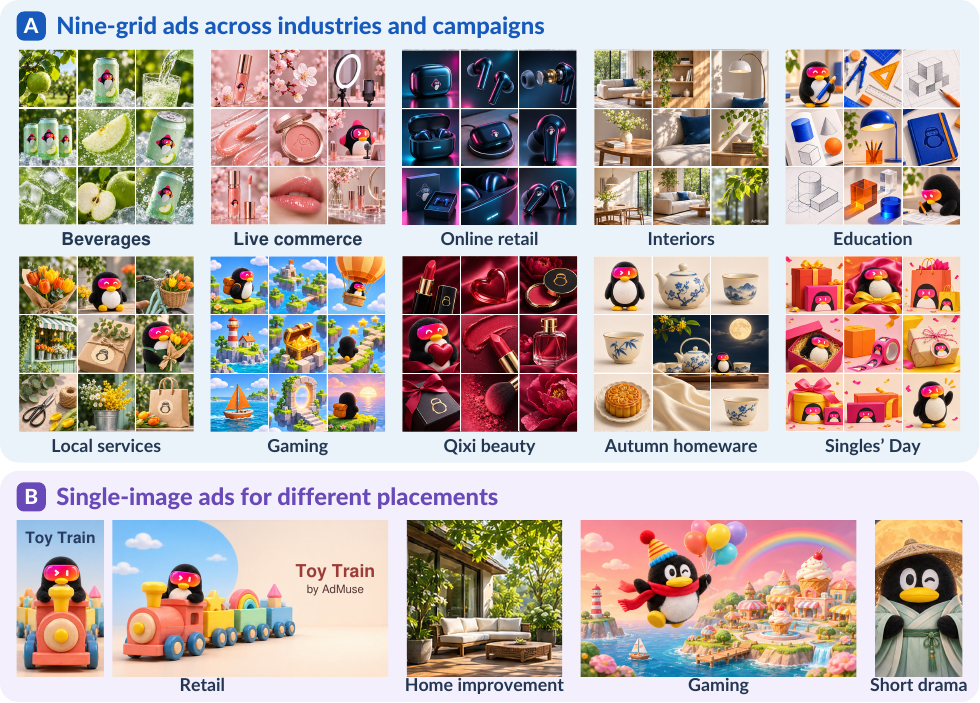}%
\caption{Two ad formats supported by \sysname{}. (A) Each nine-panel grid forms one ad, spanning different industries and campaigns. (B) Single-image ads adapt to different placements. The toy train appears in both portrait and landscape layouts. Throughout this report, AI-generated illustrations replace the original commercial imagery.}
\label{fig:product-teaser}
\label{fig:application-examples}
\end{minipage}\par
\newpage

\section{Introduction}
\label{sec:intro}

Commercial image advertising rarely fails because modern generators
cannot paint a sharp picture; it fails because turning sparse merchant
assets into placement-ready, click-worthy creatives is a constrained
planning problem. Across Tencent Ads (AMS), the same product must adapt
to radically different canvases---for example, placing copy above the
subject in a portrait feed slot versus shifting it to the right in a
landscape banner (Figure~\ref{fig:product-teaser}B). Nowhere is this
production gap sharper than in WeChat Moments nine-grid ads, where nine
square panels must operate at two scales at once: arresting attention
as a unified $3\times 3$ composition in the feed, while rewarding closer
inspection with accurate product details when individual panels are
tapped open. In WeChat Moments auction traffic, nine-grid ads generate
a disproportionately large share of revenue relative to their share of
creative assets, yet more than half of advertisers never run them
because assembling nine coherent, faithful panels from a handful of
product photographs---often just one---remains prohibitively costly.

We present \sysname{}, part of Tencent AdMuse, an image advertising
agent that plans and generates creatives across placements
(Figure~\ref{fig:product-teaser}). Because retail nine-grid ads combine
high commercial leverage with the most demanding multi-panel planning
problem under sparse inputs, we centre our design and quantitative
evaluation on retail nine-grid advertising throughout this report, and
illustrate single-image and cross-industry extensions in
Section~\ref{sec:limitations}.

\begin{figure}[htbp]
\centering
\resizebox{\linewidth}{!}{%
\begin{tikzpicture}[x=1bp,y=-1bp,inner sep=0pt,outer sep=0pt]
\node[anchor=north west] at (0,0) {\includegraphics[width=470bp]{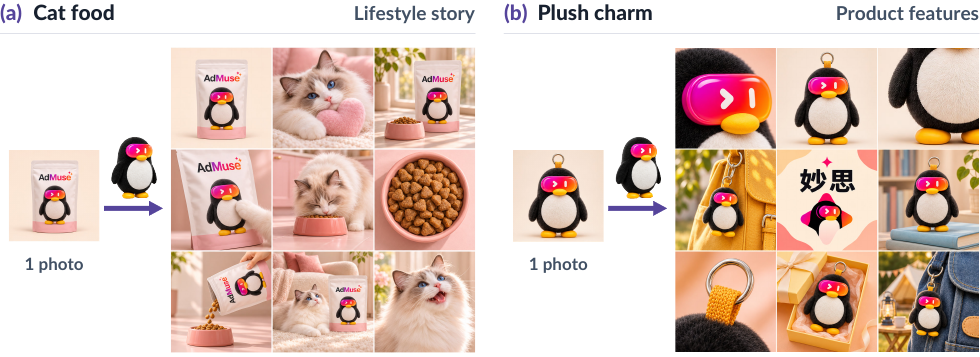}};
\foreach \dx in {0,242}{
  \begin{scope}[shift={(\dx,0)}]
  \draw[rounded corners=3bp,draw=violet!22!white,line width=.55bp] (0.7,33) rectangle (51.3,139);
  \node[text=violet!62!black,font=\sffamily\bfseries\fontsize{7.5bp}{9bp}\selectfont] at (26,42) {Input};
  \fill[violet!6!white,rounded corners=7.5bp] (6,49) rectangle (46,64);
  \begin{scope}[text=violet!62!black,font=\sffamily\bfseries\fontsize{8bp}{9bp}\selectfont]
    \node at (12,56.5) {1};
    \draw[violet!62!black,line width=.8bp,line cap=round,line join=round]
      (16.4,56.5) -- (22.6,56.5) ++(-2,-2) -- ++(2,2) -- ++(-2,2);
    \node at (27,56.5) {9};
  \end{scope}
  \foreach \gx in {0,1,2} \foreach \gy in {0,1,2}{
    \fill[violet!33!white,rounded corners=.45bp]
      (32+3.5*\gx,51.75+3.5*\gy) rectangle ++(2.5,2.5);
  }
  \fill[violet!65!blue,rounded corners=.45bp] (32,51.75) rectangle ++(2.5,2.5);
  \end{scope}
}
\end{tikzpicture}}
\caption{Planning nine panels from one product image. The cat food ad (a)
combines packaging shots with everyday feeding scenes (the kibble is
illustrative, as the reference shows only the pouch). The plush charm ad
(b) highlights the key ring, plush texture and ways to attach the charm.}
\label{fig:sparse-inputs}
\end{figure}

Building an automated agent that can turn one or a few product photos
into high-performing nine-grid ads exposes three tightly coupled
challenges. First, \textbf{multi-panel grounding under sparse inputs}:
a nine-grid ad cannot simply repeat one shot nine times, nor can it
hallucinate unseen product angles or unsupported claims. The agent must
assign complementary roles across all nine panels, trace every visual
detail and copy claim back to merchant evidence, and still vary emphasis
across multiple ads for the same SKU. In Figure~\ref{fig:sparse-inputs}a,
a single photograph of a cat food pouch must anchor both packaging shots
and everyday feeding scenes, whereas adding an ingredient list opens a
second narrative centred on nutrition. In Figure~\ref{fig:sparse-inputs}b,
the surrounding backpacks and outdoor backdrops may vary freely across
panels, yet the clasp and plush texture of the charm must remain
faithful to the reference.

Second, \textbf{layout cold-start for new products}: even when an agent
understands what a product looks like, deciding \emph{which} nine-panel
composition will actually engage shoppers is difficult for a new item
with no click history. Effective structures---such as checkerboard
alternation or $2\times 2$ hero blocks---are best learned from
platform-scale delivery outcomes rather than guessed from scratch, and
AMS logs tens of billions of ad delivery events daily. Third,
\textbf{tension between visual fidelity and click appeal}: a structurally
sound plan still passes through a stochastic image generator and can
render the wrong product variant, while two visually flawless grids can
differ markedly in how persuasively they communicate a selling point.
Satisfying commercial review is a hard binary constraint, whereas
attracting clicks is a relative preference---calling for separate checks
on rendered quality and predicted click-through rate (CTR).

\Needspace{9\baselineskip}
Rather than retraining an end-to-end image generator for advertising
constraints, \sysname{} keeps the rendering backend frozen and focuses
learning on \emph{creative planning} through three design choices that
directly answer these challenges:
\begin{enumerate}[leftmargin=1.6em,itemsep=3pt,topsep=4pt]
\setlength{\emergencystretch}{1.2em}
\item \textbf{Joint nine-panel planning with pre-render validation.}
      From the merchant's raw assets, \sysname{} separates what can be
      claimed (a source-grounded product brief) from what can be shown
      (an indexed asset catalogue). Conditioned on both and on retrieved
      templates, the planner jointly assigns every panel's role,
      reference IDs and prompt (Figures~\ref{fig:framework}
      and~\ref{fig:planning-mechanism}), while a validator screens out
      unsupported angles, claims and structural conflicts before any
      image is rendered.
\item \textbf{Delivery-grounded pattern reuse across products.}
      To overcome layout cold-start, we mine AMS delivery logs for
      high-performing ads and cluster them by grid structure,
      composition, visual style and narrative sequence into
      category-indexed templates (Section~\ref{sec:insight}). Each
      template separates the cross-panel skeleton to preserve from the
      product-specific content to adapt.
\item \textbf{Coupled dual-loop optimisation.}
      To align planning with both commercial review and user clicks, we
      pair two feedback loops operating on complementary timescales
      (Section~\ref{sec:optimization}). An \emph{outer loop} refreshes
      the creative library daily from observed live delivery outcomes,
      immediately expanding the layouts the planner can retrieve without
      touching model weights. An \emph{inner loop} refines a self-hosted
      \plannerbackbone{} planner via supervised fine-tuning (SFT),
      Critic-gated direct preference optimisation (DPO) and online group
      relative policy optimisation (GRPO) using rendered-grid feedback
      from a Quality Critic and a unified CTR reward model. Over time,
      the two loops reinforce each other: stronger plans pass review
      more often, earn live delivery, and feed winning examples back
      into the library.
\end{enumerate}

Our empirical evaluation follows a four-step verification chain. We
first establish that both automated judges are reliable: the Quality
Critic matches human consensus far better than frontier multimodal
baselines (Section~\ref{sec:exp-critic}), and our unified CTR reward
model ranks held-out ad pairs consistently across three industries
(Section~\ref{sec:exp-reward}). Second, we evaluate the full system
offline across 157 matched retail products, where \sysname{} raises the
Critic pass rate by \systempassgap\,pp over the deployed frontier-API
production baseline while achieving a \systemnet{} net win rate under
the CTR reward model (Section~\ref{sec:exp-e2e}). Third, holding
decoding and rendering fixed across 154 products, we trace how each
inner-loop stage contributes: SFT, DPO and GRPO steadily lift the Critic
pass rate from \basepass{} (Qwen baseline) to \grpopass{} and reach a
\grponet{} net win rate (Section~\ref{sec:exp-training}). Finally, to
verify that offline proxy gains translate into real user behaviour, we
run a two-week live traffic comparison after two months of dual-loop
iteration, observing a \liveCTRlift{} relative CTR lift over
advertiser-created nine-grid ads for the same campaigns
(Section~\ref{sec:exp-online}).
\section{Related Work}
\label{sec:related}

Turning sparse merchant photographs into coordinated nine-grid ads sits
at the intersection of three research threads: preserving product
fidelity during synthesis (Section~\ref{sec:related-fidelity}),
planning structured layouts from retrieved examples
(Section~\ref{sec:related-planning}), and improving agents from
automated quality checks and delivery feedback
(Section~\ref{sec:related-reward}). Whereas prior work predominantly
treats ad creation as single-image synthesis or single-creative scoring,
\sysname{} lifts fidelity verification, layout planning and dual-loop
optimisation to the level of a nine-panel visual narrative.

\subsection{Product Fidelity in Advertising}
\label{sec:related-fidelity}

Recontextualising a product into a fresh scene helps highlight its use
cases, yet even subtle drift in colour shade, silhouette or label text
can turn an ad into a depiction of a different SKU---misleading shoppers
and triggering compliance rejection. Subject-driven generation methods
such as DreamBooth address identity preservation across scenes
\citep{ruiz2023dreambooth}, and recent benchmarks explicitly evaluate
whether synthesised subjects match their references
\citep{slobodkin2025refvnli} and retain fine-grained product attributes
after editing \citep{melekhov2026vcape}.

Dedicated commercial ad generators go a step further by arranging copy
and graphic elements around a product to suit its category and selling
points \citep{gao2025postermaker,fan2026autopp,xu2026commercegen}.
However, these systems generate one poster or hero image at a time. In
a nine-grid ad, fidelity and information allocation are intertwined: a
close-up earns its panel only if it reveals detail that other panels
omit---such as fabric weave invisible in a full-length view---while
remaining strictly consistent with the same merchant references. We
therefore ground claims in a source-tracked product brief before
rendering and verify rendered product fidelity panel by panel against
the exact references used.

\subsection{Layout Planning and Reference Selection}
\label{sec:related-planning}

A rich body of work controls spatial composition through explicit
layouts and regional prompts
\citep{feng2023layoutgpt,lin2023layoutprompter,yang2024rpg,hsu2023posterlayout},
and retrieval-augmented layout methods such as RALF borrow structural
priors from visually similar examples \citep{horita2024ralf}. In
commercial retail, however, visual similarity alone is an unreliable
proxy for feasibility: a visually appealing layout may call for camera
angles, lifestyle scenes or packaging close-ups that the merchant simply
did not supply.

Effective reuse therefore demands separating transferable visual
structure from product-specific content. Concept--Knowledge (C--K)
encoding formalises this separation for single-image ad redesign,
retaining the reference ad's structural skeleton while adapting content
elements to a new marketing goal \citep{luo2026redesign}. \sysname{}
lifts this separation to the multi-panel grid: each library template
captures the cross-panel relationships shared by a cluster of winning
ads, paired with concrete exemplars showing how those relations map onto
real products.

Translating retrieved templates into executable rendering plans also
connects to agentic planning. General frameworks such as ReAct
interleave reasoning with environment actions \citep{yao2023react}, and
in video advertising AgenticGen trains separate policies for creative
strategy selection and draft generation \citep{agenticgen}. In
nine-grid ads, by contrast, layout selection and panel-level planning
are tightly coupled: altering the grid structure immediately changes
which reference images multiple panels require and whether panels merge
into a shared canvas. Our planner therefore evaluates candidate layouts
against the merchant's asset catalogue and jointly outputs the grid
layout alongside every panel's role, reference assignments and prompt
in a single validated plan.

\subsection{Learning from Quality and Delivery Feedback}
\label{sec:related-reward}

Meeting every visual and compliance requirement is necessary for
delivery, yet it does not guarantee shopper engagement. Prior research
connects visual aesthetics and composition to click prediction
\citep{jiang2023adsee,yang2024cg4ctr,chen2025ctrdriven}, edits creatives
along CTR-sensitive visual attributes \citep{ecc2026}, investigates
human evaluation protocols for generated ads \citep{du2024reliablead},
and models interactions among creative components \citep{gu2025genco}.
These approaches evaluate or modify one creative in isolation rather
than optimising a coordinated nine-panel planner for downstream CTR.

Preference-based learning offers a natural route to optimising creative
policies from pairwise comparisons
\citep{christiano2017preferences,ouyang2022instructgpt}, and ad serving
logs provide comparisons at massive scale. Even so, raw CTR is heavily
confounded by ad position, exposure allocation and algorithmic audience
matching
\citep{joachims2017unbiased,wang2018positionbias,chen2020debias,algorithmcreative2026}:
one creative can record a higher CTR simply because it reached a more
click-prone audience. Comparing creatives from the same advertiser for
the same product under matched delivery conditions mitigates---though
cannot fully remove---this confounding, and motivates uncertainty-aware
training when impression counts are low.

Because live traffic cannot sit inside an offline RL loop, policy
optimisation must rely on learned critics and reward models, which
introduce failure modes of their own. Rubric-guided LLM judges
\citep{zheng2023judging} and multimodal critics
\citep{chen2024mllmjudge,xiong2025llavacritic,wang2025unifiedreward}
enable scalable evaluation, yet multimodal judges can still hallucinate
absent objects or attributes \citep{after2026}, and aggressive
optimisation against a learned proxy risks reward hacking and metric
drift \citep{gao2023overoptimization,skalse2022rewardgaming}. To guard
against both risks, we calibrate our Quality Critic against consensus
human labels, evaluate CTR ranking on held-out delivery logs, gate DPO
pairs on quality pass status, and verify end-to-end gains in live
traffic (Sections~\ref{sec:exp-critic}, \ref{sec:exp-reward}
and~\ref{sec:exp-online}).

Finally, feedback need not act only on model weights; it can also
evolve the external context an agent conditions on. Automatic prompt
optimisers iteratively rewrite instructions and demonstrations from
textual critique
\citep{pryzant2023protegi,yang2024opro,opsahl2024miprov2,yuksekgonul2024textgrad,ding2026scaling},
including for ad generation \citep{ding2026automatic}, while recent
studies examine context engineering \citep{zhang2026revisiting},
self-improving agents \citep{xue2026past} and evolving skill libraries
during RL \citep{xia2026skillrl,zhu2026trackrl}. Crucially, those
methods grow external memory solely from the agent's own trajectories.
\sysname{}'s outer loop instead mines platform-wide live delivery logs
every day---capturing winning creative patterns produced both outside
and inside the system---so that non-parametric creative knowledge and
inner-loop weight updates continuously reinforce one another.
\setlength{\textfloatsep}{15pt plus 2pt minus 3pt}
\Needspace{10\baselineskip}
\section{The \sysname Framework}
\label{sec:framework}

\subsection{Problem Formulation and Overview}
\label{sec:formulation}

\keypoint{We formulate nine-grid advertising as constrained CTR
maximisation over a frozen image generator: because human review and
live clicks are unavailable inside training, we learn a dedicated proxy
for each and couple parametric policy updates with daily external-memory
updates.}

\begin{figure}[!t]
\centering
\includegraphics[page=1,width=\linewidth,trim=0 0 14bp 0,clip]{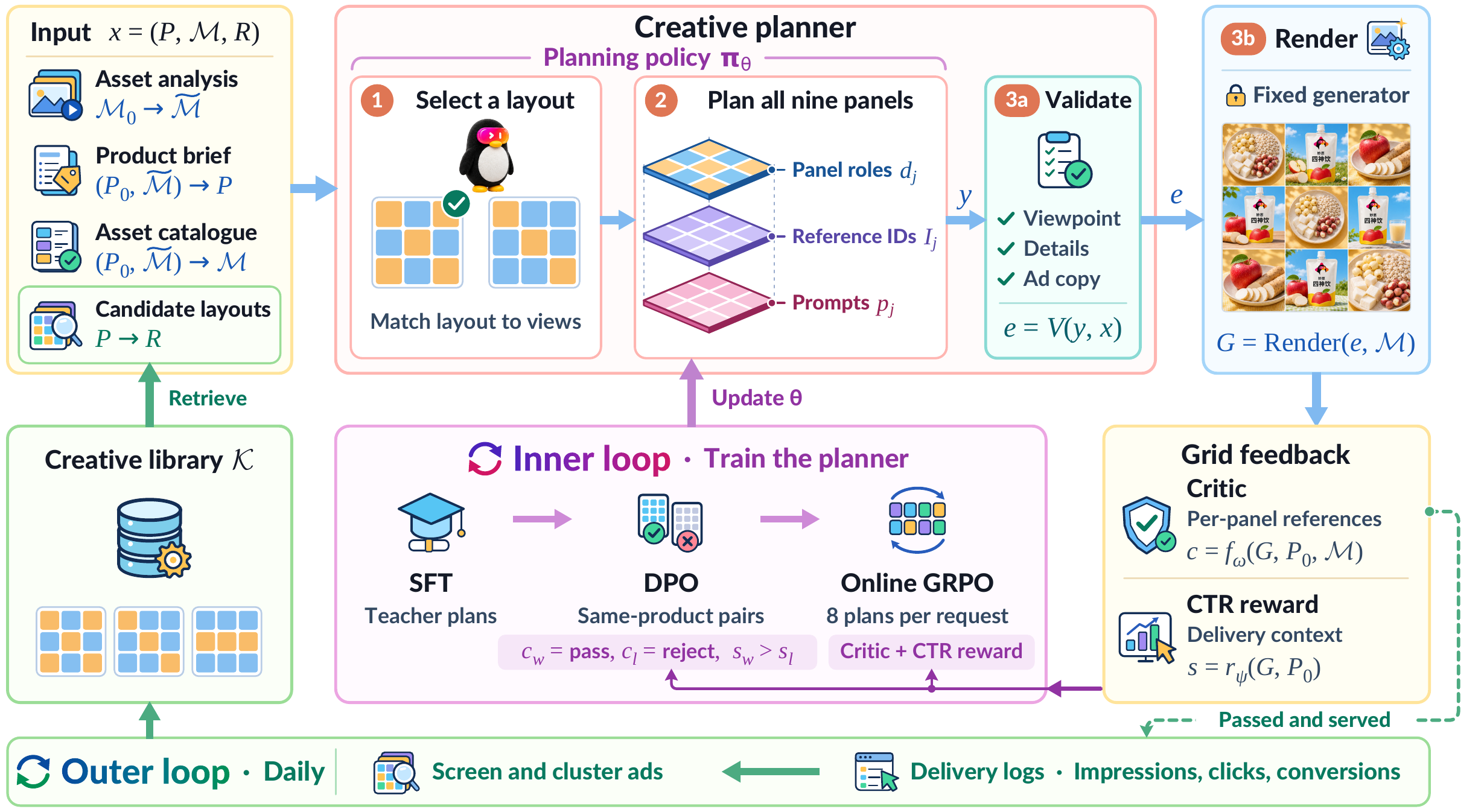}
\caption{The two feedback loops in \sysname{}. Retrieval uses the
product brief $P$. Within the
creative planner, the policy $\pi_\theta$ selects a layout from $R$
and assigns a role $d_j$, reference IDs $I_j$ and a prompt $p_j$ to
each panel (steps~1 and~2). The validator $V$ checks the plan and
issues instructions $e$ (3a). A separate, frozen generator renders
$G$ (3b). Both feedback models use $P_0$. The Critic also checks
each panel against its references. The inner loop uses the verdict
$c$ and score $s$ to update only $\theta$. The dashed arrow traces
approved and served ads into the delivery logs, which inform daily updates to
the creative library $\mathcal K$ in the outer loop.}
\label{fig:framework}
\end{figure}

Every incoming request $\mathcal X_0=(P_0,\mathcal M_0)$ pairs raw
request metadata $P_0$ (product title, category, ad copy, advertiser
identity and delivery settings supplied by the request or upstream
services) with raw visual assets $\mathcal M_0$ (photographs or videos).
Rather than feeding these noisy inputs directly into generation,
\sysname{} structures the pipeline into four stages
(Figure~\ref{fig:framework}). First, candidate visuals are annotated
once to produce $\widetilde{\mathcal M}$, from which two parallel
operations derive an indexed asset catalogue $\mathcal M$ (what the ad
may show) and a source-grounded product brief $P$ (what the ad may
claim; Section~\ref{sec:material}). Second, using $P$, the system
retrieves candidate layout templates $R$ from a category-indexed
creative library $\mathcal K$ (Section~\ref{sec:insight}). Third, given
the structured input $x=(P,\mathcal M,R)$, the planning policy
$\pi_\theta$ samples a joint nine-panel plan $y$, which a validator $V$
verifies and compiles into executable instructions $e$
(Section~\ref{sec:planning}). Finally, a frozen rendering backend
synthesises and stitches the ordered nine-grid ad $G=(g_1,\ldots,g_9)$
(Section~\ref{sec:generation}):
\begin{equation}
\label{eq:pipeline}
x=(P,\mathcal M,R), \quad
y\sim\pi_\theta(\cdot\mid x),\quad
e=V(y,x),\quad G=\mathrm{Render}(e,\mathcal M).
\end{equation}

\Needspace{7\baselineskip}
In production, our ultimate objective is to maximise the post-delivery
click-through rate $\mathrm{CTR}(G)$ over grids that satisfy human
commercial review. Denoting $q(P_0,\mathcal M,G)=1$ when human reviewers
accept $G$ given request metadata $P_0$ and references $\mathcal M$ (and
$0$ otherwise), we aim to solve
\begin{equation}
\label{eq:objective}
\max_{\theta}\;
\mathbb{E}_{\mathcal X_0}\,
\mathbb{E}_{y\sim\pi_\theta(\cdot\mid x)}
\bigl[\,\mathrm{CTR}(G)\,\bigr]
\quad\text{subject to}\quad
q(P_0,\mathcal M,G)=1.
\end{equation}
\space Optimising~\eqref{eq:objective} directly is infeasible for three
reasons: human review is too slow and costly to run at training scale,
actual CTR is observed only after live traffic delivery, and image
rendering is non-differentiable with respect to $\theta$. We therefore
keep the generator frozen and train two complementary feedback models
that both condition on $P_0$ (with preprocessing left implicit;
Section~\ref{sec:quality}). The \emph{Quality Critic} models the hard
review constraint via a binary verdict $c=f_\omega(G,P_0,\mathcal M)$,
while the \emph{CTR reward model} assigns a continuous ranking score
$s=r_\psi(G,P_0)$ that compares grids for the same advertiser and
product under comparable delivery conditions.

As illustrated in Figure~\ref{fig:framework}, these signals drive two
coupled loops that improve distinct parts of the system on different
timescales. The \emph{outer loop} acts on non-parametric memory: it
updates the creative library $\mathcal K$ every day from live delivery
logs, refreshing the retrieved candidate layouts $R$ even when $P$,
$\mathcal M$ and $\theta$ remain unchanged
(Section~\ref{sec:outer-loop}). The \emph{inner loop} acts on policy
weights: using Critic verdicts $c$ and CTR scores $s$ on rendered grids,
it refines $\pi_\theta$ through supervised fine-tuning, Critic-gated DPO
and online GRPO—where eight freshly sampled plans per request have their
Critic pass indicators and CTR rewards standardised separately within
the group before taking a weighted sum as the advantage
(Sections~\ref{sec:dpo} and~\ref{sec:grpo}). Crucially, the two loops
form a self-reinforcing flywheel: as the inner loop strengthens
$\pi_\theta$, more grids pass review and enter live traffic, and those
that perform strongly in real delivery flow back into $\mathcal K$ via
the outer loop, enriching the templates available to future requests.

\begin{figure}[!t]
\centering
\includegraphics[width=\linewidth]{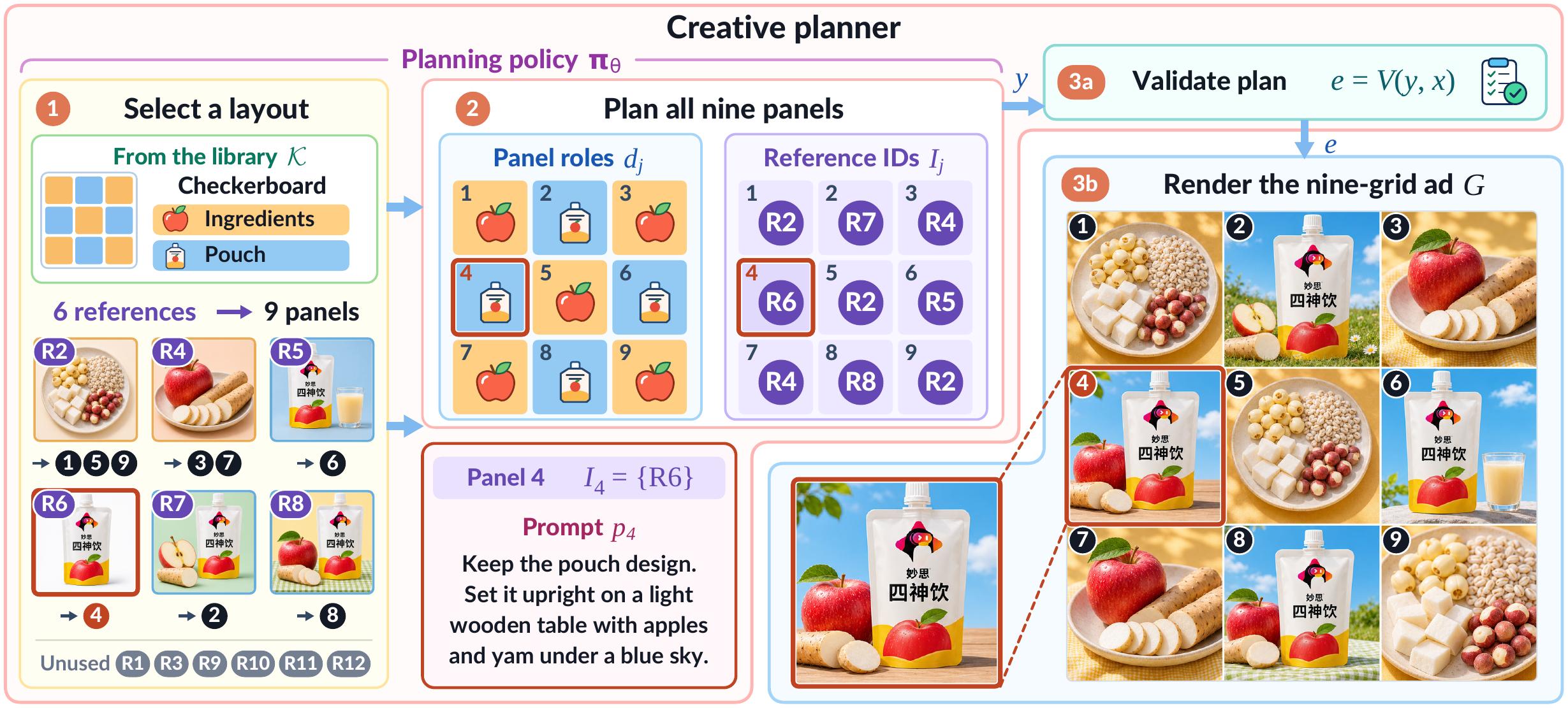}
\caption{Six references support all nine panels of the Sishen drink ad.
Steps follow Figure~\ref{fig:framework}. R1--R12 identify catalogue images
and 1--9 identify panels. Purple marks the selected references (with R6
highlighted in red); red outlines trace panel~4 from R6
($I_4=\{\mathrm{R6}\}$) through its role, reference ID, prompt and
rendered output. The images are illustrative reconstructions.
The prompt is abridged and translated.}
\label{fig:beverage-plan}
\end{figure}

\FloatBarrier
\paragraph{End-to-end walkthrough.}
Before detailing each module in Sections~\ref{sec:material}--\ref{sec:generation},
Figure~\ref{fig:beverage-plan} traces a single request for a Sishen
herbal drink from catalogue to rendered grid. Among four retrieved
layouts, the top-ranked template requires a photograph of the drink
simmering in a pot, which is absent from the merchant's twelve catalogue
images (R1--R12). Rather than hallucinating an unsupported cooking shot,
the planner pivots to the second-ranked checkerboard layout that
alternates raw ingredients and pouches, covering all nine panels with
just six references: panels~1, 5 and~9 reuse R2 at different scales,
panels~3 and~7 share R4, and panels~2, 4, 6 and~8 map to R7, R6, R5 and
R8, respectively. Tracing panel~4 (red outline), validator $V$ verifies
that the pouch description in $p_4$ matches R6 before the frozen
generator places the pouch upright on a wooden table alongside an apple
and slices of Chinese yam.

\Needspace{9\baselineskip}
\subsection{Material Selection and Product Understanding}
\label{sec:material}

\keypoint{We annotate merchant visuals once and split the output in
parallel into an asset catalogue of renderable references and a
source-grounded product brief, cleanly separating what an ad can show
from what it can claim.}

Raw merchant uploads rarely map one-to-one onto usable generation
references. A tightly cropped label photograph, for instance, may be
unsuitable for rendering the outer package, yet it may be the only place
where the net weight is legibly printed: the planner should be able to
quote that weight in ad copy while using a cleaner hero shot to render
the package. Treating reference selection and factual extraction as one
monolithic filter would either discard valid facts or admit poor visual
references. We therefore decouple the two outputs downstream of a single
shared annotation pass.

\paragraph{Annotating candidate images.}
Given raw visual assets $\mathcal M_0$, preprocessing extracts sampled
frames from any video inputs into a unified candidate pool, removes
low-resolution images, deduplicates near-identical assets, and sends up
to a system-configured cap of candidates to a vision-language model
(VLM) to obtain $\widetilde{\mathcal M}=\operatorname{Analyse}(\mathcal M_0)$.
For every candidate, the VLM classifies its view type, generates a
visual description and transcribes all legible text. We preserve the
advertiser's original main- or detail-view designation alongside these
annotations rather than overwriting it (Appendix~\ref{app:assets}).

From this shared pool $\widetilde{\mathcal M}$ and the raw metadata
$P_0$, two operations run in parallel:
\[
  \mathcal M=\operatorname{Select}(P_0,\widetilde{\mathcal M}),
  \qquad
  P=\operatorname{Understand}(P_0,\widetilde{\mathcal M}).
\]
Because both read $\widetilde{\mathcal M}$, product understanding can
still harvest transcribed specifications from a tightly cropped image
even if $\operatorname{Select}$ excludes it from rendering. To preserve
full traceability, image-derived facts in $P$ cite their source IDs in
$\widetilde{\mathcal M}$ and metadata-derived facts cite fields of
$P_0$, whereas the planner references renderable images exclusively via
their request-specific catalogue IDs in $\mathcal M$ (such as R1--R12
in Figure~\ref{fig:beverage-plan}).

\paragraph{Selecting references for the asset catalogue.}
Building on the resolution and deduplication filters,
$\operatorname{Select}$ applies format- and category-conditioned quality
checks derived from $P_0$. A retail request, for example, drops
incomplete product views while retaining close-ups whose focal subject
the VLM judges clearly legible, whereas a gaming request filters out
overexposed frames. Every entry retained in
$\mathcal M\subseteq\widetilde{\mathcal M}$ receives a request-specific
ID linked to its source ID, source URL, VLM annotations and original
main/detail tag.

\paragraph{Building the product brief.}
At minimum, the brief $P$ retains the product title and category from
$P_0$. For retail requests with product understanding enabled, a second
model call synthesises relevant fields of $P_0$ with the visual
descriptions and transcribed text in $\widetilde{\mathcal M}$ into
structured attributes, selling points, a summary of available camera
views and suggested target audiences. Keeping audience inferences
strictly separate from verifiable facts prevents speculative targeting
notes from leaking into ad copy, while the view summary allows
downstream layout retrieval to screen out templates incompatible with
the supplied visuals (Section~\ref{sec:insight}).

To curb hallucinated marketing claims at the source, extraction prompts
enforce strict provenance rules: structured specifications such as net
weight must originate from the product title or transcribed image text,
while selling points explicitly stated in supplied ad copy may also be
included. The model must preserve exact wording, units and qualifiers
along with source citations; a visual description can confirm that a
packaging shot exists, but it can never justify an unstated claim such
as \emph{no added sugar}. Together, $P$ and $\mathcal M$ give the
planner clear boundaries: $P$ governs what the ad may say, and
$\mathcal M$ governs what the ad may show.
\subsection{Creative Insight and Retrieval}
\label{sec:insight}

\keypoint{To solve layout cold-start for new products, we distil
high-performing platform ads into category-indexed templates and
retrieve product-compatible candidate layouts from the brief $P$.}

Once $P$ and $\mathcal M$ bound what an ad can claim and depict, the
planner still faces a layout cold-start problem: for a new product with
no click history, which nine-panel arrangement is likely to engage
shoppers? Rather than asking the planner to invent grid structures from
scratch, we mine proven creative patterns from platform delivery logs
into a creative library $\mathcal K$ and retrieve compatible candidates
at inference time. Here we describe how $\mathcal K$ is structured and
queried; Section~\ref{sec:outer-loop} details how daily delivery logs
continuously refresh it in the outer loop.

\begin{figure}[!t]
\centering\includegraphics[width=\linewidth]{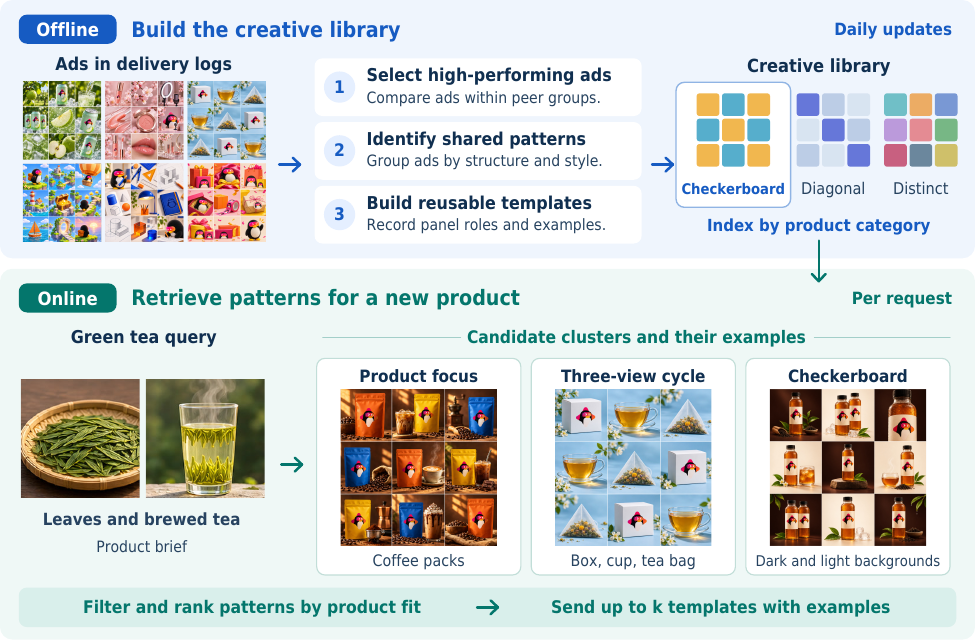}
\caption{Building and querying the creative library. In the upper row, matching
colours indicate the same panel role. Below, the product brief $P$ guides
retrieval for a green tea ad. The planner can reuse the checkerboard
in the bottled tea example by alternating dry leaves and brewed tea
in place of dark and light backgrounds.}
\label{fig:insight-reuse}
\end{figure}

\paragraph{Structured representation of the creative library.}
Each daily ingestion pass transforms recent high-performing ads into
category-indexed reusable templates through three steps (top row of
Figure~\ref{fig:insight-reuse}):

\noindent\textbf{1. Stratifying and selecting high-performing ads.}
Raw ad logs are heavily confounded by placement, category and delivery
stage, so comparing global CTRs directly would surface artefacts rather
than strong creatives. We first deduplicate creatives via asset
fingerprints and stratify ads by identical format, placement,
fourth-level product category and lifecycle stage, taking each group's
total clicks over total impressions as its baseline CTR. To prevent
noisy low-traffic spikes or a single advertiser from dominating a
category, we enforce a minimum impression threshold and cap ads per
advertiser. Within each stratum, smoothed CTR orders candidates, while
confidence bounds on raw CTR separate reliable winners from
underperformers; ads that meet conversion-rate thresholds also qualify.
In sparse long-tail categories where few ads clear statistical bars, we
still retain representative visuals without assigning performance labels
so retrieval has concrete structural references
(Appendix~\ref{app:protocol}).

\noindent\textbf{2. Parsing and clustering shared creative patterns.}
Visual similarity alone cannot separate creative strategies---two ads
with identical colour palettes may use completely different narratives,
such as diagonal product repetition versus a step-by-step usage
sequence. We therefore parse every selected ad into 106 structured
fields spanning grid, panel and element levels: a VLM labels subjects
and panel roles, image embeddings capture stylistic similarity, OCR
locates overlay text, and SAM~3 supplies object detections
\citep{carion2025sam3}. Crucially, semantic labels are stored separately
from bounding boxes so a missed detection is never mistaken for an
element's absence, while cross-panel analysis detects repeated shots,
multi-panel spans and complementary view sequences. From these features,
a decision tree trained on expert-labelled ads groups creatives that
share a \emph{pattern}---defined jointly by grid structure, composition,
visual style and narrative sequence---into category-indexed
\emph{clusters} (Appendix~\ref{app:protocol} also evaluates a separate
pairwise clustering model).

\noindent\textbf{3. Distilling reusable templates.}
To make clusters transferable across products, we abstract each cluster
into a \emph{template} specifying which panel roles and cross-panel
relationships to preserve and which product-specific content to replace.
Each template summarises five dimensions---layout, colour palette,
narrative sequence, text--image placement and the role of human
subjects---together with representative exemplars, applicability scope
and a flag indicating whether multiple ads support the pattern (since a
single ad illustrates an idea but cannot yet prove recurrence).

\paragraph{Retrieving candidate layouts online.}
At inference time, we traverse the category hierarchy in $\mathcal K$
using the product brief $P$. A neural fit scorer evaluates several
cluster profiles in a single call and estimates each pattern's fit
probability $a_r$ independently, deliberately omitting historical
delivery metrics so retrieval prioritises product compatibility over
past traffic bias. An optional pre-screen uses $P$'s view summary to
exclude layouts that obviously conflict with available visuals
($h_r=0$, else $h_r=1$), leaving fine-grained reference verification to
the planner (Section~\ref{sec:planning}). From the examined pool
$\mathcal R$, the main library returns up to $k$ eligible patterns
clearing a minimum fit threshold $\tau$:
\begin{equation}
\label{eq:retrieval}
R_{\mathrm{main}}=\operatorname*{TopK}_{r\in\mathcal R:\;a_r\geq\tau,\;h_r=1} a_r,
\qquad a_r=p_\phi(\mathrm{fit}\mid P,r).
\end{equation}
When fewer than $k$ candidates qualify, search backs off up the category
hierarchy (and may still return an empty set if no pattern fits), while
an exact campaign match can append a curated template to the shortlist
(Appendix~\ref{app:protocol}).

The bottom row of Figure~\ref{fig:insight-reuse} illustrates why
transferring structure rather than content is decisive. For a green tea
merchant supplying only dry-leaf and brewed-tea shots, the first two
retrieved layouts fail because they depend on packaging or tea-bag
photographs. The third candidate---a bottled tea ad arranged as a
dark/light checkerboard across corners, centre and edge slots---transfers
cleanly: the planner preserves the alternating visual rhythm by placing
dry leaves in the corners and centre and brewed tea in the remaining
four panels, while sourcing every product claim and visual detail from
the merchant's own materials.
\subsection{Joint Creative Planning}
\label{sec:planning}

\keypoint{Rather than decoupling layout choice from panel design, the
planner aligns retrieved templates $R$ with catalogue $\mathcal M$ and
brief $P$ in one joint nine-panel plan $y$, which validator $V$ verifies
for structure and evidence grounding before rendering.}

Retrieved templates $R$ supply proven grid structures, yet retrieval
inspects only the summary brief $P$ and cannot verify whether individual
panels are supported by the merchant's concrete images in $\mathcal M$.
Moreover, because a nine-grid ad must read coherently as a whole while
delivering distinct information in every tile---pairing, for example, a
hero product shot with a feature close-up and an in-use scene---choosing
a layout and assigning panel references are inseparable decisions. In
production, our planning policy $\pi_\theta$ is a self-hosted
\plannerbackbone{} student distilled from frontier API teachers
(\planteachers{}), enabling direct parameter optimisation from Critic
and CTR feedback in the inner loop (Section~\ref{sec:sft-init}).

\begin{figure}[!t]
\centering
\definecolor{ink}{HTML}{102E4D}
\definecolor{mid}{HTML}{324F6D}
\definecolor{sky}{HTML}{1459C2}
\definecolor{palesky}{HTML}{EDF4FE}
\definecolor{mint}{HTML}{007B71}
\definecolor{unsupported}{HTML}{B13251}
\definecolor{palemint}{HTML}{EDF8F5}
\definecolor{product}{HTML}{315FA9}
\definecolor{texture}{HTML}{38A78D}
\definecolor{claim}{HTML}{E5A331}
\definecolor{pack}{HTML}{92A3BA}
\definecolor{clay}{HTML}{8865BE}
\newcommand{\cpMechSymb}[1]{\ensuremath{#1}}
\newcommand{\cpMechBoxc}[6]{\fill[#1,rounded corners=#2bp] (#3,#4) rectangle (#5,#6);}
\newcommand{\cpMechArr}[4]{\draw[#1,line width=2.35bp] (#2,#4)--(#3,#4) ++(-7,-6.0)--++(7,6.0)--++(-7,6.0);}
\newcommand{\cpMechDownarr}[3]{\draw[#1,line width=2.35bp] (#2,#3) ++(-6,-7)--++(6,7)--++(6,-7);}
\newcommand{\cpMechChip}[3]{\cpMechBoxc{#1}{7}{20}{#2-15}{111}{#2+15}\node[lead,white] at (65.5,#2){#3};}
\newcommand{\cpMechStep}[6]{%
  \fill[#1!11] (#2,#3) circle [radius=14.5bp];
  \node[lead,text=#1] at (#2,#3) {#4};
  \node[bold,anchor=west] at (#2+26,#3-12) {#5};
  \node[body,anchor=west] at (#2+26,#3+12) {#6};}
\newcommand{\cpMechPolicy}{\ensuremath{\pi_\theta}}
\newcommand{\cpMechField}[3]{%
  \node[body,anchor=base west] at (199,#1) {#2};
  \node[body,anchor=base west] at (317,#1) {#3};}
\resizebox{\linewidth}{!}{%
\begin{tikzpicture}[x=1bp,y=-1bp,inner sep=0pt,outer sep=0pt,line cap=round,line join=round,
  font=\sffamily\fontsize{17.5}{20}\selectfont,text=ink,
  lead/.style={font=\sffamily\bfseries\fontsize{17.5}{21}\selectfont},
  title/.style={font=\sffamily\bfseries\fontsize{20.5}{24}\selectfont},
  bold/.style={font=\sffamily\bfseries\fontsize{16.8}{21}\selectfont},
  note/.style={font=\sffamily\fontsize{16}{18}\selectfont,text=mid},
  body/.style={font=\sffamily\fontsize{15.2}{19}\selectfont,text=mid}]
\path[use as bounding box] (0,0) rectangle (940,518);
\cpMechBoxc{palesky}{14}{0}{0}{940}{219}
\cpMechBoxc{palemint}{14}{0}{271}{940}{518}
\cpMechChip{sky}{30}{Propose}
\node[title,anchor=west,sky] at (126,30) {Policy \cpMechPolicy\ proposes three designs from $x$};
\foreach \i/\col in {0/product,1/texture,2/claim,3/pack,4/clay}
  \fill[\col,rounded corners=2.7bp] (592+\i*17,23.5) rectangle ++(13,13);
\node[body,anchor=west] at (684,30) {Same colour, same reference};
\begin{scope}[shift={(47.5,137)},rotate=11]
\cpMechBoxc{ink!10!palesky}{8}{-56/2-2}{-56/2+1}{56/2+2}{56/2+5}
\cpMechBoxc{white}{8}{-56/2-2}{-56/2-2}{56/2+2}{56/2+2}
\begin{scope}
\clip[rounded corners=6bp] (-56/2,-56/2) rectangle (56/2,56/2);
\node[transform shape] at (0,0) {\includegraphics[page=2,width=56bp,height=56bp]{fig06-photos.pdf}};
\end{scope}\end{scope}
\begin{scope}[shift={(89.5,137)},rotate=-11]
\cpMechBoxc{ink!10!palesky}{8}{-56/2-2}{-56/2+1}{56/2+2}{56/2+5}
\cpMechBoxc{white}{8}{-56/2-2}{-56/2-2}{56/2+2}{56/2+2}
\begin{scope}
\clip[rounded corners=6bp] (-56/2,-56/2) rectangle (56/2,56/2);
\node[transform shape] at (0,0) {\includegraphics[page=3,width=56bp,height=56bp]{fig06-photos.pdf}};
\end{scope}\end{scope}
\begin{scope}[shift={(68.5,124)},rotate=0]
\cpMechBoxc{ink!10!palesky}{8}{-66/2-2}{-66/2+1}{66/2+2}{66/2+5}
\cpMechBoxc{white}{8}{-66/2-2}{-66/2-2}{66/2+2}{66/2+2}
\begin{scope}
\clip[rounded corners=6bp] (-66/2,-66/2) rectangle (66/2,66/2);
\node[transform shape] at (0,0) {\includegraphics[page=1,width=66bp,height=66bp]{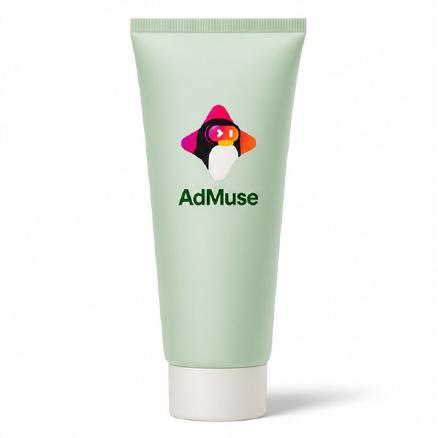}};
\end{scope}\end{scope}
\newcommand{\cpInputLabel}[3]{%
  \cpMechBoxc{sky!11}{5}{127}{#1-13}{153}{#1+13}
  \node[text=sky,font=\fontsize{20}{23}\selectfont] at (140,#1){#2};
  \node[anchor=west,text=ink,font=\sffamily\fontsize{13.2}{15.5}\selectfont] at (157,#1){#3};}
\cpInputLabel{89}{\cpMechSymb{P}}{Product brief}
\cpInputLabel{130}{\cpMechSymb{\mathcal{M}}}{Asset catalogue}
\cpInputLabel{171}{\cpMechSymb{R}}{Candidate layouts}

\cpMechArr{sky}{265}{280}{129}
\cpMechBoxc{white}{9}{287}{60}{524}{127}
\cpMechBoxc{white}{9}{287}{135}{524}{202}
\cpMechStep{sky}{312}{93.5}{1}{Select a layout}{Pick a cluster and ad}
\cpMechStep{sky}{312}{168.5}{2}{Plan all nine panels}{Assign roles and images}
\cpMechArr{sky}{535}{557}{129}
\cpMechBoxc{white}{9}{568}{60}{678}{202}
\draw[product!90,line width=1.5bp,rounded corners=9bp] (568,60) rectangle (678,202);
\begin{scope}[shift={(577.74,70)}]
\fill[texture,rounded corners=2.945bp] (0,0) rectangle ++(28.52,28.52);
\fill[pack,rounded corners=2.945bp] (31,0) rectangle ++(28.52,28.52);
\fill[texture,rounded corners=2.945bp] (62,0) rectangle ++(28.52,28.52);
\fill[product,rounded corners=2.945bp] (0,31) rectangle ++(59.52,59.52);
\fill[product,rounded corners=2.945bp] (62,31) rectangle ++(28.52,28.52);
\fill[texture,rounded corners=2.945bp] (62,62) rectangle ++(28.52,28.52);
\end{scope}
\node[bold,text=product] at (623,181) {\fontsize{15.2}{18}\selectfont 2\ensuremath{\times}2 block};
\cpMechBoxc{white}{9}{689}{60}{799}{202}
\begin{scope}[shift={(698.74,70)}]
\fill[product,rounded corners=2.945bp] (0,0) rectangle ++(28.52,28.52);
\fill[texture,rounded corners=2.945bp] (31,0) rectangle ++(28.52,28.52);
\fill[product,rounded corners=2.945bp] (62,0) rectangle ++(28.52,28.52);
\fill[texture,rounded corners=2.945bp] (0,31) rectangle ++(28.52,28.52);
\fill[claim,rounded corners=2.945bp] (31,31) rectangle ++(28.52,28.52);
\fill[texture,rounded corners=2.945bp] (62,31) rectangle ++(28.52,28.52);
\fill[product,rounded corners=2.945bp] (0,62) rectangle ++(28.52,28.52);
\fill[claim,rounded corners=2.945bp] (31,62) rectangle ++(28.52,28.52);
\fill[product,rounded corners=2.945bp] (62,62) rectangle ++(28.52,28.52);
\end{scope}
\node[bold,text=ink] at (744,181) {\fontsize{15.2}{18}\selectfont Four corners};
\cpMechBoxc{white}{9}{810}{60}{920}{202}
\begin{scope}[shift={(819.74,70)}]
\fill[product,rounded corners=2.945bp] (0,0) rectangle ++(28.52,28.52);
\fill[clay,rounded corners=2.945bp] (31,0) rectangle ++(28.52,28.52);
\fill[product,rounded corners=2.945bp] (62,0) rectangle ++(28.52,28.52);
\fill[texture,rounded corners=2.945bp] (0,31) rectangle ++(28.52,28.52);
\fill[texture,rounded corners=2.945bp] (31,31) rectangle ++(28.52,28.52);
\fill[claim,rounded corners=2.945bp] (62,31) rectangle ++(28.52,28.52);
\fill[product,rounded corners=2.945bp] (0,62) rectangle ++(28.52,28.52);
\fill[clay,rounded corners=2.945bp] (31,62) rectangle ++(28.52,28.52);
\fill[product,rounded corners=2.945bp] (62,62) rectangle ++(28.52,28.52);
\end{scope}
\node[bold,text=ink] at (865,181) {\fontsize{15.2}{18}\selectfont Top \& bottom};
\draw[sky!64,line width=1.7bp,rounded corners=6bp] (623,203) -- (623,220) -- (865,220) -- (865,203);
\draw[sky!64,line width=1.7bp] (744,203) -- (744,220);
\draw[line width=2.25bp,sky!70!mint,rounded corners=10bp] (744,220) -- (744,245) -- (691,245);
\fill[sky!70!mint] (744,220) circle [radius=3.5bp];
\draw[line width=2.25bp,mint,rounded corners=11bp] (232,245) -- (166,245) -- (166,280);
\cpMechDownarr{mint}{166}{280}
\begin{scope}[shift={(252,245)}]
\fill[mint] (-11,-8)--(11,-8)--(3,1)--(3,8)--(-3,11)--(-3,1)--cycle;
\end{scope}
\node[bold,text=mint] at (470,245) {Filter, deduplicate and sample one at random};
\cpMechChip{mint}{300}{Execute}
\node[title,anchor=west,mint] at (126,300) {Validate the plan and render each region};
\node[body,anchor=east] at (919,300) {Render once, then split into four panels};
\cpMechBoxc{white}{10}{20}{329}{426}{500}
\begin{scope}[shift={(32,341.5)}]
\fill[texture!22,rounded corners=4.75bp] (0,0) rectangle ++(46,46);
\node[bold, text=texture!54!ink] at (23,23) {1};
\fill[pack!22,rounded corners=4.75bp] (50,0) rectangle ++(46,46);
\node[bold, text=pack!54!ink] at (73,23) {2};
\fill[texture!22,rounded corners=4.75bp] (100,0) rectangle ++(46,46);
\node[bold, text=texture!54!ink] at (123,23) {3};
\fill[product!8,rounded corners=4.75bp] (0,50) rectangle ++(96,96);
\fill[product!22,rounded corners=4.75bp] (100,50) rectangle ++(46,46);
\node[bold, text=product!54!ink] at (123,73) {6};
\fill[texture!22,rounded corners=4.75bp] (100,100) rectangle ++(46,46);
\node[bold, text=texture!54!ink] at (123,123) {9};
\end{scope}

\cpMechBoxc{white}{5}{32}{391.5}{128}{487.5}
\node at (80,439.5) {\includegraphics[page=1,width=89bp,height=89bp]{fig06-photos.pdf}};
\draw[product,line width=2.4bp,rounded corners=4.75bp] (32,391.5) rectangle (128,487.5);
\draw[product!65,dash pattern=on 3bp off 3bp,line width=1.3bp] (80,393) -- (80,486) (34,439.5) -- (126,439.5);
\foreach \cellid/\cx/\cy in {4/45.5/405,5/114.5/405,7/45.5/474,8/114.5/474}{
  \node[bold,scale=.85,minimum size=21bp,rounded corners=5bp,
        fill=product!10!white,text=product!70!ink] at (\cx,\cy) {\cellid};
}
\node[lead,anchor=west] at (199,355) {Raw plan \cpMechSymb{y}\hspace{7bp}{\mdseries\fontsize{15.5}{17}\selectfont\textcolor{mid}{(example)}}};
\node[bold,anchor=west,text=product] at (199,388) {Merge panels 4, 5, 7 and 8};
\cpMechField{425}{Panel role $d_j$}{Hero image}
\cpMechField{453}{Reference IDs $I_j$}{$\{i\}$ (front view)}
\cpMechField{481}{Prompt $p_j$}{Front + back}
\cpMechArr{mint}{438}{462}{414.5}
\node[lead] at (579,350) {Validator $V$ checks image $i$};
\cpMechBoxc{white}{7}{477}{374}{549}{446}
\node at (513,410) {\includegraphics[page=1,width=66bp,height=66bp]{fig06-photos.pdf}};
\draw[mint,line width=2.8bp] (563,393)--(568,398)--(577,387);
\node[bold,mint,anchor=west] at (585,393) {Front view};
\draw[unsupported,line width=2.8bp] (565,422)--(575,432) (565,432)--(575,422);
\node[bold,unsupported,anchor=west] at (585,427) {Back view};
\cpMechBoxc{mint!12}{7}{476}{456}{682}{495}
\node[bold,mint] at (579,475.5) {$e$ \enspace$\rightarrow$\enspace Front view only};
\cpMechArr{mint}{692}{720}{414.5}
\begin{scope}[shift={(825,414.5)}]
\cpMechBoxc{white}{8}{-90}{-90}{90}{90}
\begin{scope}
\clip[rounded corners=5bp] (-86,-86) rectangle (86,86);
\node at (0,0) {\includegraphics[page=4,width=172bp]{fig06-photos.pdf}};
\end{scope}
\draw[white,line width=4.2bp,rounded corners=4bp] (-85,-28.67) rectangle (28.67,85);
\draw[product,line width=2.2bp,rounded corners=4bp] (-85,-28.67) rectangle (28.67,85);
\end{scope}
\end{tikzpicture}}
\caption{Selecting and executing a plan. In the optional candidate-pool
mode (Section~\ref{sec:extensions}), the planner proposes three
designs, the validator removes infeasible designs and duplicates, and
the planner draws one at random (in the default single-plan mode,
steps~1--2 yield one plan directly). The lower row shows how the
validator revises the prompt to match front-view reference $i$. The
generator renders the blue-outlined $2\times2$ merged block once and
splits it into four panels.}
\label{fig:planning-mechanism}
\end{figure}

\paragraph{From retrieval to joint planning.}
Conditioned on $x=(P,\mathcal M,R)$, the planner inspects the catalogue's
view descriptions and transcribed text to test which candidate layouts
in $R$ are physically executable without re-encoding raw images
(Sections~\ref{sec:material} and~\ref{sec:insight}). In the default
single-plan mode, it selects a cluster and then a representative example
while logging both rationales; when the optional candidate-pool mode is
enabled, it instead proposes three distinct candidate designs and
samples one after filtering and deduplication
(Figure~\ref{fig:planning-mechanism}, Section~\ref{sec:extensions}).
From the chosen exemplar, the planner transfers structural
properties---relative panel positions, repetition rhythm, text--image
balance and narrative order \citep{hsu2023posterlayout,horita2024ralf}---while
grounding every brand mark, colour variant, quantity and promotional
offer strictly in the current request.

\newcommand{\cpPanelStructure}{%
\paragraph{Two-level plan representation and cross-panel dependencies.}
Drawing on structured layout generation
\citep{seol2024posterllama,jiang2023layoutformer} and regional image
synthesis \citep{yang2024rpg,li2023gligen}, we index panels
$1,\ldots,9$ in row-major order and parse plan $y$ at two levels. At the
grid level, the plan specifies the chosen pattern $r\in R$, primary
selling point $t$, repeated-image groups $\mathcal U$ and contiguous
rectangular merged blocks $\mathcal B$. At the panel level, each panel
$j$ specifies a functional role $d_j$, reference IDs $I_j$ and a
rendering prompt $p_j$ (covering visual style and overlay copy):
\begin{equation}
\label{eq:plan}
\Pi(y)=\left(r,t,\mathcal U,\mathcal B,
  \{(d_j,I_j,p_j)\}_{j=1}^{9}\right).
\end{equation}
Explicitly modelling $\mathcal U$ and $\mathcal B$ is essential because
reference IDs $I_j$ alone are ambiguous across three distinct visual
relationships. Panels~1, 5 and~9 in Figure~\ref{fig:beverage-plan} all
cite R2 yet render distinct crops and scales; by contrast, panels in a
repeated group $U\in\mathcal U$ duplicate one exact rendered image,
whereas panels in a merged block $B\in\mathcal B$ form tiles of a single
seamless canvas. Separating these cases lets the generator render each
merged block---such as the $2\times 2$ block $\{4,5,7,8\}$ in
Figure~\ref{fig:planning-mechanism}---once and slice it cleanly without
boundary seams.

\paragraph{Pre-render validation and prompt grounding.}
Even when a plan cites valid reference IDs, a language model can easily
hallucinate angles or claims absent from the source photos. In step~3a
of Figure~\ref{fig:framework}, validator $V$ acts as a deterministic and
evidence-checking guardrail before any GPU rendering call is made.
Structurally, $V$ verifies that all nine panels carry complete
instructions, every merged block $B\in\mathcal B$ forms a contiguous
rectangle, no two groups in $\mathcal U\cup\mathcal B$ overlap, every ID
in $I_j$ exists in $\mathcal M$, and panels within a shared group or
merged block carry identical $(I_j,p_j)$. Semantically, $V$ checks each
prompt's requested viewing angle, visible parts and item count against
its cited references---trimming or rewriting only conflicting or
unsupported phrases---and requires product facts and overlay copy to
trace back to $P$ or high-confidence OCR in $\mathcal M$. If a view
indispensable to the plan is missing altogether, the pipeline flags the
gap and halts before rendering.

Once verified, $V$ compiles $y$ into region-level execution instructions
$e=V(y,x)$. Figure~\ref{fig:planning-mechanism} illustrates this
guardrail in action: the draft plan assigns front-view reference $i$ to
the blue panels and asks for both front and back views of the tube.
Validator $V$ catches that reference~$i$ depicts only the front, strips
the unsupported back view, and emits a single merged-block instruction
for $\{4,5,7,8\}$ while rendering panel~6 separately (whereas the second
candidate assigns the same photo to four independent corner panels).
Section~\ref{sec:generation} describes how these validated instructions
are rendered and assembled into $G$.}

\cpPanelStructure

\subsection{Image Generation and Composition}
\label{sec:generation}

\keypoint{Because planner learning never backpropagates through pixel
synthesis, the rendering stage remains backend-agnostic (using
\imagebackend{} in production and all experiments), followed by
geometry-preserving splitting and $3\times 3$ stitching into the exact
in-feed view evaluated downstream.}

\paragraph{Backend-agnostic region rendering.}
With validated region instructions $e$ in hand (step~3b of
Figure~\ref{fig:framework}), the renderer executes all non-overlapping
regions concurrently---covering both standalone panels and merged
rectangular blocks $B\in\mathcal B$. Decoupling planning from
differentiable rendering allows \sysname{} to work with any image
generation backend supporting image-to-image (I2I) and text-to-image
(T2I) synthesis; in our online deployment and every experiment reported
here, we fix the backend to \imagebackend{}. Under I2I, the renderer
pairs the prompt $p_j$ with the catalogue references indexed by $I_j$;
under T2I, it conditions on $p_j$ alone, which planners occasionally
invoke for text-only tiles such as lead-generation callouts. Whenever a
clean source photograph already fits a square slot without modification,
it can also pass through directly. Each $w\times h$ merged block is
synthesised in a single call at the closest backend-supported aspect
ratio to $w:h$. If any region still fails after backend fallback, the
pipeline aborts assembly rather than emitting a broken grid.

\paragraph{Geometry-preserving splitting and grid composition.}
Post-processing ensures that rendered regions assemble without aspect
distortion or misaligned seams. Because a backend's nearest supported
aspect ratio may differ slightly from an exact $w:h$ tile ratio, each
merged block is aspect-preservingly rescaled and centre-cropped to exact
$w\times h$ multiples before uniform slicing along its local row and
column coordinates. When an entire $3\times 3$ grid is produced as one
single canvas, a gutter-aware splitter scans near the one-third and
two-third axes and outer margins for high-luminance white separator
bands, removes those borders prior to cropping, and falls back to
uniform thirds if any resulting slice would become overly narrow.
Identical repeated panels reuse one rendered asset to avoid redundant
generation. Every child panel is then orientation-normalised and resized
to the uniform $800\times 800$ square delivery resolution. Finally, the
nine ordered panels are stitched onto a white $3\times 3$ canvas with
uniform gutters to construct the composite grid $G$---reproducing the
exact in-feed layout that users see and that both the Quality Critic and
the CTR reward model subsequently score.
\space

\Needspace{10\baselineskip}
\subsection{Serving Optimisations and Modular Extensions}
\label{sec:extensions}

\keypoint{Two serving mechanisms make production inference compact and
diverse, while two modular knowledge extensions enrich planning with
delivery attribution, external trends and concise design rules.}

To deploy the core pipeline at platform scale---and to explore richer
planning priors without confounding the controlled benchmarks in
Sections~\ref{sec:exp-e2e} and~\ref{sec:exp-training}---we organise four
supporting components into two groups by their operational role.

\paragraph{Automatic prompt optimisation (APO) and compression.}
Long, verbose planning prompts inflate serving latency and dilute
attention over critical product facts. We therefore iteratively refine
category-specific planning instructions against observed failure modes.
While full prompts are preserved when collecting teacher demonstrations,
for student training and online serving we compress demonstration
examples and catalogue entries without dropping product facts or
reference mappings, cutting mean input length by 62.21\% in characters
(Appendix~\ref{app:planning}).

\paragraph{Candidate pools for creative diversity.}
\label{sec:planning-diversity}
Even an accurate planner can fall into repetitive compositions when a
merchant requests multiple ads for the same product. In an optional
candidate-pool mode, the planner proposes three distinct grid designs in
one pass and explains how their panel roles and references differ
(Figure~\ref{fig:planning-mechanism}). After validator $V$ discards
infeasible or duplicate proposals, the planner samples one surviving
design at random and expands it into nine panel instructions. Across
three requests per retail product in a standalone evaluation, this
unguided pool raised the mean effective number of distinct ads from
1.52 under independent planning to 2.59---a relative gain of
approximately 70.4\% (Appendix~\ref{app:planning}).

\paragraph{Deep Research (DR) prototype.}
\label{sec:insight-dr}\label{sec:insight-attribution}
Extending the retrieval stage in Section~\ref{sec:insight}, the DR
prototype analyses delivery logs across comparable campaigns to surface
design attributes correlated with stronger CTR, guiding both template
selection and element retention. In parallel, DR monitors external
sources for upcoming festivals and category-relevant trends, proposing
timely visual motifs and copy angles---such as the Qixi beauty and
Singles' Day campaigns shown in Figure~\ref{fig:product-teaser}A
(Appendix~\ref{app:dr}).

\paragraph{Visual memory and rule internalisation.}
Because general design advice buried in long prompts is easily ignored,
we contrast same-product, same-price ads that achieved divergent CTRs
and distil their visual differences into concrete layout and copy rules.
The planner can retrieve these rules at inference time or internalise
effective rules through reinforcement learning so that it applies them
without explicit prompting (Appendix~\ref{app:memory}).
\Needspace{7\baselineskip}
\section{Quality Control and Relative CTR Prediction}
\label{sec:quality}

\keypoint{Commercial ad evaluation cannot be collapsed into a single
scalar: the Quality Critic enforces a hard delivery threshold by
detecting panel-level defects, whereas the CTR reward model ranks
which of two same-product ads is more likely to earn a click.}

Even after pre-render validation, stochastic image synthesis can still
introduce subtle commercial errors---an eye-catching close-up may depict
the wrong product variant, while two completely faithful grids can
differ sharply in how persuasively they communicate a selling point.
Quality compliance is therefore an asymmetric hard constraint (one
defective panel disqualifies all nine), whereas click appeal is a
continuous, context-dependent preference. Following the separation of
rubric-based critique from outcome-based reward in AgenticGen
\citep{agenticgen}, we learn two dedicated feedback models: a Quality
Critic trained on human-annotated grids (Section~\ref{sec:critic}) and a
unified CTR reward model trained on platform delivery logs
(Section~\ref{sec:reward}), before showing how they are reconciled
during planner training (Section~\ref{sec:quality-conflict}).

\subsection{Quality Critic}
\label{sec:critic}

\keypoint{Because a single flawed panel can disqualify an entire
nine-grid ad, the Quality Critic verifies every panel against its exact
rendering references and pinpoints both the violated criterion and the
supporting evidence.}

\paragraph{Task and deduplicated panel--reference alignment.}
Built on a \plannerbackbone{} backbone (with weights independent of the
planner), the Quality Critic evaluates any rendered retail grid $G$
whose panels map back to their source references. Given request metadata
$P_0$ (product name, category, merchant attributes, ad copy and
image-extracted attributes from preprocessing) together with the
references in $\mathcal M$, it estimates whether $G$ meets the human
review standard in~\eqref{eq:objective}:
\[
c=f_\omega(G,P_0,\mathcal M)
\in\{\mathrm{pass},\mathrm{reject}\}.
\]
To keep the notation concise, the panel-to-reference mapping is left
implicit. Constructing that mapping cleanly is critical for multimodal
accuracy: repeating the same reference photograph across multiple panels
bloats context and invites cross-panel confusion. We therefore match the
image URLs in validated instructions $e$ against $\mathcal M$,
deduplicate the referenced photos and assign local review IDs (which
need not match the planner's IDs while preserving the exact
panel--image correspondence). In Figure~\ref{fig:beverage-plan}, for
example, panels~1, 5 and~9 all cite R2; the Critic sees the photograph
beside panel~1 and only its review ID beside panels~5 and~9.

\paragraph{Training objective.}
In production and RL diagnostics alike, a bare pass/reject bit is too
opaque to tell human reviewers or engineers which tile failed and why.
Building on multimodal critique and reward modelling
\citep{xiong2025llavacritic,wang2025unifiedreward}, we start from an SFT
checkpoint and refine the Critic with GRPO to output both an overall
verdict and structured per-defect diagnoses (violated criterion, panel
index and visual/textual evidence). Training rewards directly align the
Critic with human consensus on overall verdict and defective-panel
localisation, alongside explanation quality and format adherence
(Appendix~\ref{app:critic-dims}).

\begin{figure}[!t]
\centering
\includegraphics[width=\linewidth]{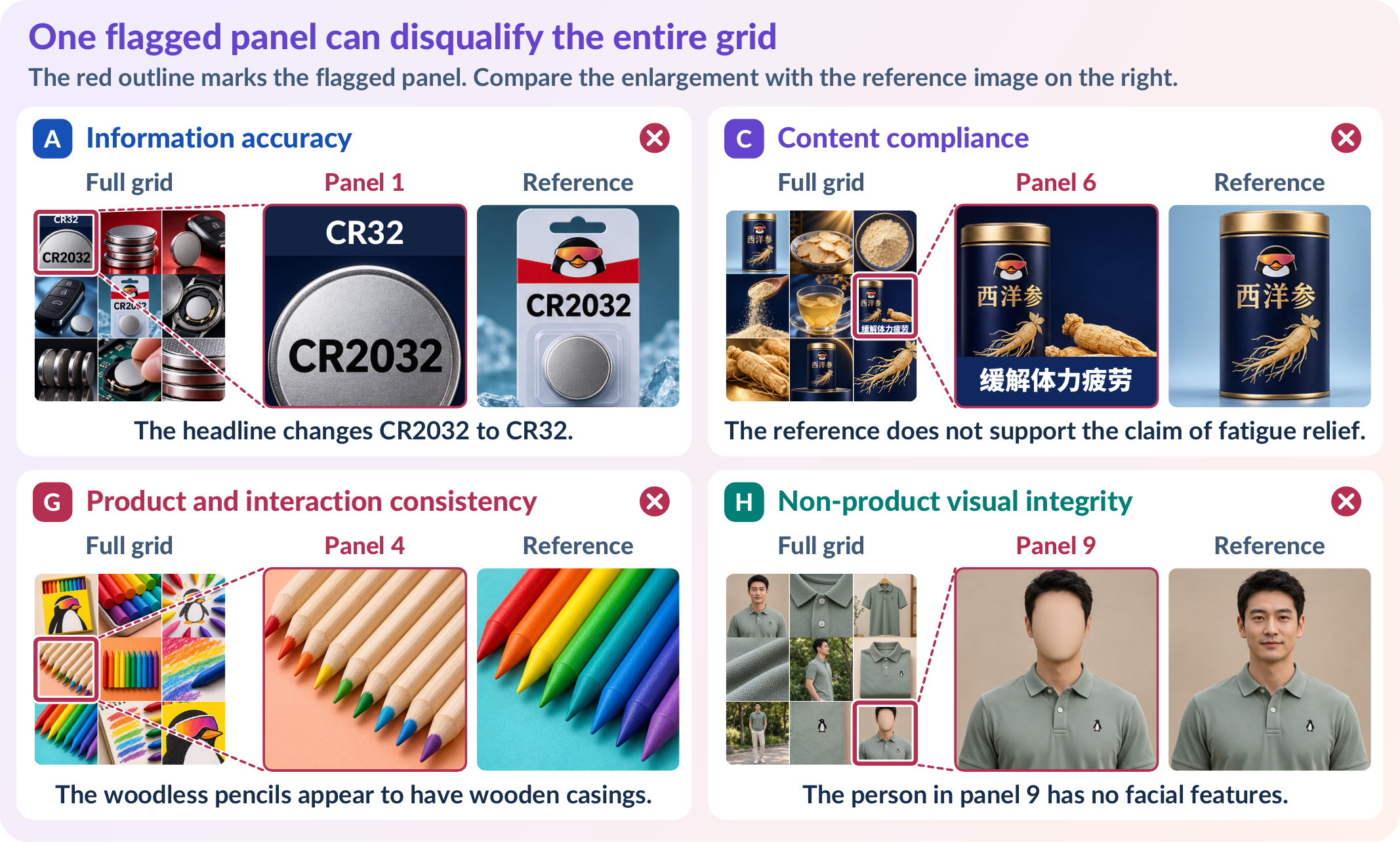}
\caption{Four defects that can disqualify a retail ad. Each example
shows the grid, an enlargement of the panel outlined in red and its
reference. These illustrations reconstruct errors observed in planner
rollouts. Of the ten criteria in Appendix~\ref{app:critic-dims}
(Table~\ref{tab:critic-dims}), only A, C, G and H can trigger rejection.}
\label{fig:critic-check}
\end{figure}

\paragraph{From panel defects to a grid-level veto.}
Across our ten-dimension retail review rubric (Table~\ref{tab:critic-dims}),
four hard criteria trigger automatic grid rejection whenever even one
panel violates them. Figure~\ref{fig:critic-check} reconstructs four
representative failure modes observed in planner rollouts: inaccurate
information (\texttt{A}, where panel~1 prints battery model CR32 instead
of CR2032 shown on the battery and reference), unsubstantiated
compliance claims (\texttt{C}, where panel~6 claims American ginseng
relieves fatigue without merchant evidence), product/interaction
mismatch (\texttt{G}, where panel~4 gives woodless coloured pencils
wooden casings), and non-product visual corruption (\texttt{H}, where
the person in panel~9 lacks facial features).

\paragraph{Evaluation protocol.}
We first validate how reliably the Critic reproduces human consensus on
both grid verdicts and panel localisation (Section~\ref{sec:exp-critic}).
Across all downstream system and planner benchmarks, the Critic weights
are then held frozen, defining the Critic pass rate as the share of
matched-product grids receiving \textsc{pass}
(Section~\ref{sec:exp-setup}).

\subsection{CTR Reward Model}
\label{sec:reward}

\keypoint{To capture relative click appeal across industries without
confounding from targeting or traffic variance, a single unified CTR
reward model learns from same-product delivery logs using two-stage
training and Jeffreys uncertainty weighting.}

\paragraph{Task and unified cross-industry design.}
Rather than maintaining separate ranking models per business line, we
train one unified CTR reward model on a \rewardbackbone{} backbone
shared across e-commerce, gaming and lead generation. Given the rendered
composite grid $G$ and request metadata $P_0$---spanning both the
product offer (category, copy, catalogue type) and delivery context
(campaign settings, placement, audience targeting)---a linear head emits
a single scalar score $s=r_\psi(G,P_0)$. Scoring the stitched $3\times 3$
grid jointly with $P_0$ lets the model weigh overall visual hierarchy
against copy and targeting, while remaining independent of the planner's
internal brief $P$ (if a retail request omits the advertiser name,
preprocessing can fill in a packaging-transcribed brand from
Section~\ref{sec:material}). Because the model cannot observe an
individual viewer's real-time browsing history, $s_i$ is strictly a
relative ranking score rather than a calibrated click probability, and
is used solely to compare grids from the same advertiser and product
under comparable delivery conditions.

\Needspace{8\baselineskip}
\paragraph{Two-stage training and uncertainty weighting.}
Real ad logs present two statistical hurdles: many products have only a
single delivered creative (unusable for pairwise loss alone), and
low-impression creatives suffer severe CTR noise. We address the first
hurdle with two-stage training: pointwise pre-training regresses
individual log CTRs across all delivered ads, and group post-training
then groups up to four creatives per advertiser and product to jointly
optimise individual log-CTR regression and within-group pairwise
preferences. For any pair $(i,j)$ with positive observed CTRs and
$\ell_i=\ln(100\cdot\mathrm{CTR}_i)$, the soft preference target and
predicted preference are
\begin{equation}
\label{eq:reward-target}
q_{ij}=\sigma(\ell_i-\ell_j)
 =\frac{\mathrm{CTR}_i}{\mathrm{CTR}_i+\mathrm{CTR}_j},
\qquad \widehat q_{ij}=\sigma(s_i-s_j).
\end{equation}
Notice the second hurdle immediately exposed by~\eqref{eq:reward-target}:
an ad with twice its rival's CTR receives the exact same soft target
$q_{ij}=2/3$ whether it stems from 2 versus 1 clicks over 100
impressions or from 200 versus 100 clicks over 10,000 impressions, even
though the latter provides vastly stronger statistical evidence. To
prevent noisy low-traffic pairs from distorting the gradients, we
estimate the uncertainty of each log-CTR observation from both clicks
and impressions under a Jeffreys prior \citep{jeffreys1946invariant} and
down-weight high-uncertainty observations in both the regression and
ranking losses (Appendix~\ref{app:reward}).

\paragraph{Evaluation protocol.}
We verify ranking reliability on held-out delivery pairs across all
three industries (Section~\ref{sec:exp-reward}). In downstream planner
comparisons, the sign and magnitude of the raw score difference between
two grids for the same product determine wins, ties and losses, which
aggregate across matched products into the net win rate
(Section~\ref{sec:exp-training}).

\begin{figure}[!t]
\centering
\includegraphics[width=\linewidth]{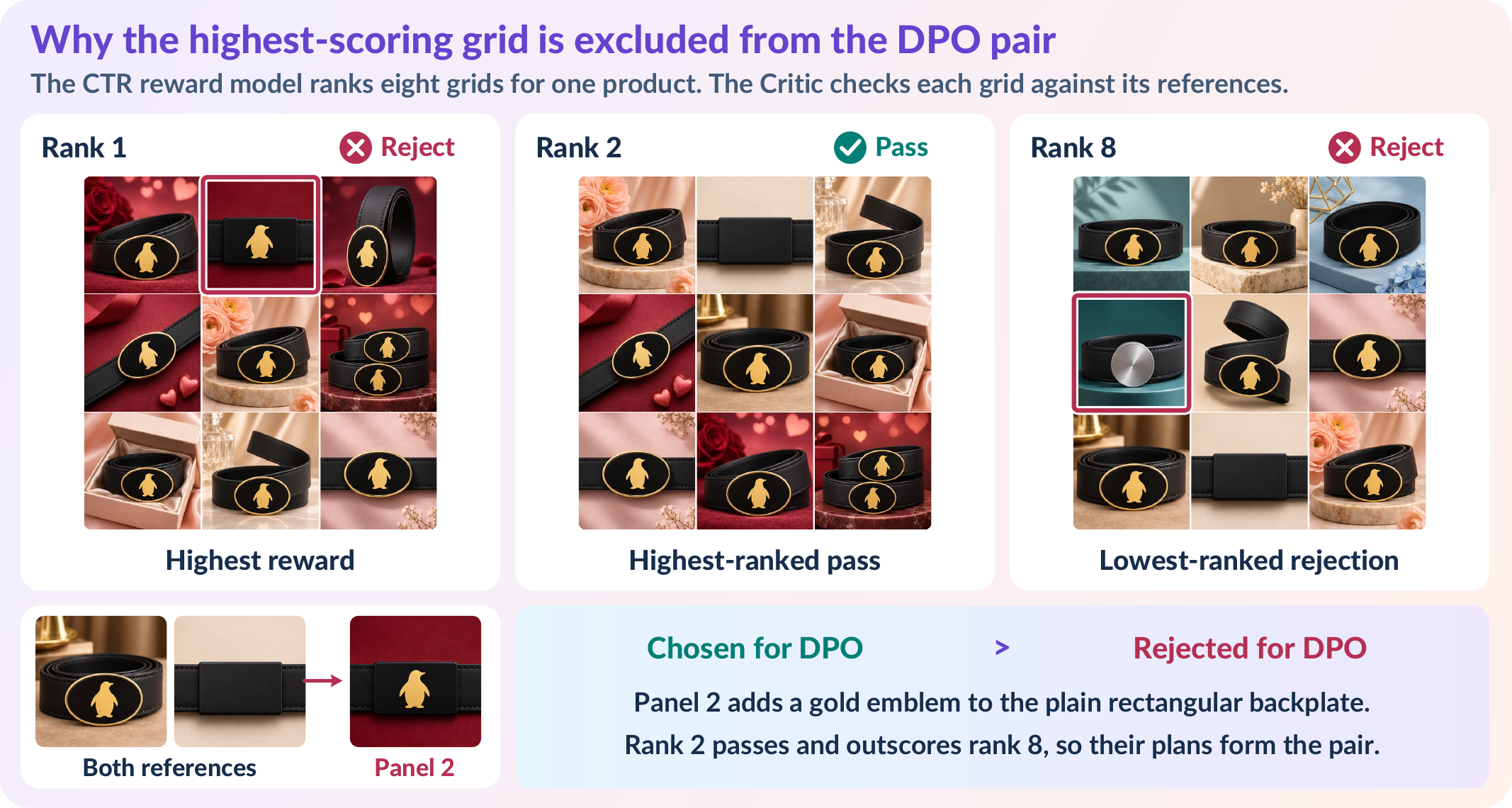}
\caption{DPO pair selection for a belt ad, shown with redrawn examples.
Red outlines mark the flagged panels: panel~2 in rank~1 adds a gold
emblem to the plain backplate (contrasted with both references at bottom
left), and panel~4 in rank~8 replaces the oval buckle with a round silver
one. Rankings and Critic verdicts refer to the original grids. The rule
in Section~\ref{sec:dpo} pairs ranks~2 and~8.}
\label{fig:critic-pair}
\end{figure}

\subsection{Reconciling Quality and CTR Feedback for Planner Training}
\label{sec:quality-conflict}

\keypoint{Optimising CTR alone rewards defective grids that look
striking: DPO therefore gates positive examples on Critic approval, and
online GRPO standardises Critic pass status and CTR score separately
within each group before combining them.}

Figure~\ref{fig:critic-pair} illustrates why the two judges frequently
disagree and why naive CTR maximisation fails. Among eight candidate
belt grids, the CTR reward model ranks candidate~1 highest---yet the
Quality Critic rejects it for a buckle mismatch in panel~2. Compared
against the two references at bottom left, the real belt bears a gold
emblem only on its oval buckle face while the rectangular backplate is
plain; candidate~1 hallucinates a gold penguin onto that plain
backplate. Candidate~8, ranked lowest, separately replaces the oval
buckle in panel~4 with a round silver one. Because an unfaithful grid
cannot be delivered regardless of its predicted CTR, our DPO pairing
rule discards rank~1 and pairs the highest-scoring \emph{passing}
candidate (rank~2) against the lowest-scoring \emph{rejected} candidate
(rank~8).

This quality gate sharply reduces commercial errors during DPO, yet it
also creates a natural ceiling: once the planner improves and produces
multiple passing grids for the same product, DPO cannot form a pair from
two passing candidates and thus stops sharpening click appeal among
valid creatives. Online GRPO removes this bottleneck by learning from
all eight sampled grids per request. Simply adding a continuous CTR
score to a binary pass indicator would let large reward gaps swamp the
quality constraint; we therefore standardise each signal independently
within the group before forming a weighted sum (Section~\ref{sec:grpo}).
Under this normalisation, a constant signal contributes zero variance:
when all eight grids pass, only CTR differences steer the update,
whereas whenever verdicts diverge, passing the Critic directly boosts a
plan's advantage. We additionally verify pass rate and completion rate
when selecting checkpoints (Section~\ref{sec:selection}).
\section{Dual-Loop Optimisation}
\label{sec:optimization}

\keypoint{Rather than expecting model weights alone to absorb daily
market shifts---or static retrieval alone to fix planning errors---we
couple two complementary loops: a daily non-parametric outer loop
updating the creative library $\mathcal K$, and a parametric inner loop
refining the planner $\pi_\theta$ through SFT, Critic-gated DPO and
online GRPO.}

Improving commercial ad planning requires learning on two fundamentally
different timescales. Creative trends, seasonal motifs and winning grid
structures shift every day across platform traffic, making weight
retraining too slow to track them on its own. Conversely, retrieving
stronger templates cannot teach a planner how to ground prompts
faithfully or avoid visual defects when adapting a layout to sparse
merchant photos. \sysname{} therefore separates \emph{what patterns are
available} from \emph{how the policy composes them}: an outer loop
refreshes external memory $\mathcal K$ daily from live delivery logs,
while an inner loop updates policy weights $\pi_\theta$ from rendered
Critic and CTR feedback---and as stronger plans earn live delivery,
their winners feed back into $\mathcal K$ to close the loop.

\subsection{Outer Loop: Updating the Creative Library}
\label{sec:outer-loop}

\keypoint{Because the outer loop updates non-parametric creative memory
directly from live delivery logs, newly effective layouts become
retrievable on the very next request without retraining.}

\paragraph{Grounding library admission in live delivery.}
Only grids approved by the Critic may enter live traffic; once served,
their impressions, clicks and conversions flow into the same platform
delivery logs as advertiser-created ads (Figure~\ref{fig:framework}).
Each day, we group ads by comparable delivery context and admit new
examples only when they satisfy both minimum exposure requirements and
observed click-through or conversion thresholds
(Appendix~\ref{app:protocol}). Crucially, a high predicted CTR reward
alone never qualifies a grid for $\mathcal K$: grounding admission in
real user outcomes prevents the library from degenerating into an echo
chamber of proxy-model biases.

Because campaigns optimise for different business goals, ads sharing
one layout can qualify under complementary metrics. In one education
cluster whose comparison-group baseline CTR was 1.65\%, two ads
qualified on click performance (CTR lower confidence bounds of 2.31\%
and 1.84\%), whereas a third missed the CTR bar yet cleared the
conversion-rate threshold. Retaining all three strengthens the cluster's
structural evidence, while the planner still verifies at inference time
whether a new merchant's assets can execute that layout.

\paragraph{Maintaining clusters without unnecessary churn.}
Within each leaf category, newly admitted ads either join an existing
pattern cluster or seed a new one. Ranking cluster members by CTR,
recency and consistency, we keep up to ten representative exemplars per
cluster. An LLM writes the cluster's shared pattern description on the
day it forms. Thereafter, regenerating descriptions every day would be
costly and noisy whenever only minor rank swaps occur; we therefore
compare the current member set against the baseline list used for the
last successful description and trigger a rewrite only once new members
reach half the baseline list's size (ignoring pure rank changes, and
advancing the baseline only after the rewrite succeeds).

\begin{figure}[!t]
\centering\includegraphics[width=\linewidth]{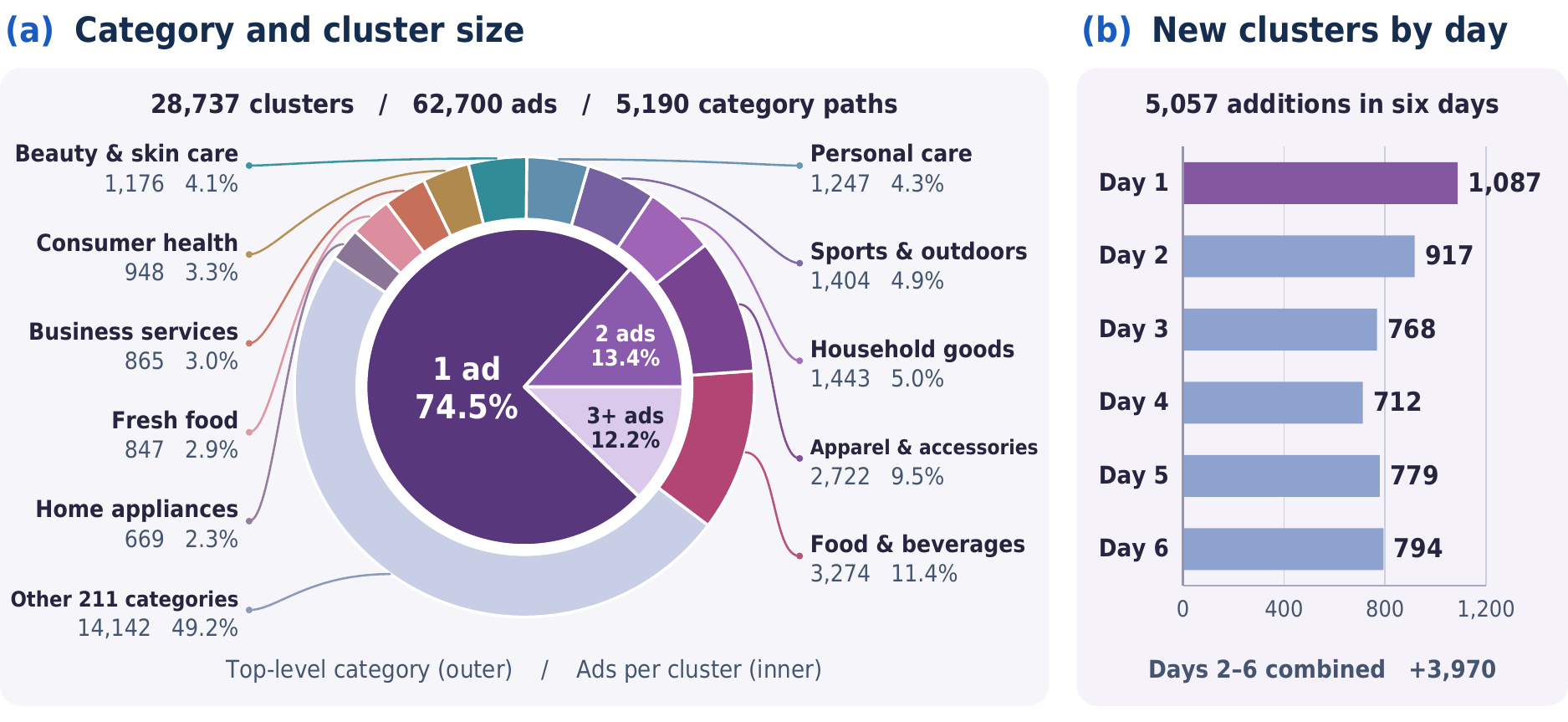}
\caption{Coverage and growth of the nine-grid library. (a) Final
snapshot of 28,737 clusters across 5,190 category paths: the outer
ring groups clusters by top-level category and the inner circle groups
them by ads per cluster. (b) Clusters first recorded across six
complete daily ingestion runs (1--6 December). The purple bar shows
the 1,087 additions on day~1; the blue bars sum to 3,970 additions
over days~2--6 (5,057 in total).}
\label{fig:coverage}
\end{figure}

\paragraph{Library coverage and growth.}
Across six complete daily ingestion runs (1--6 December), the library
expanded from 5,154 to 5,190 category paths and from 24,699 to 28,669
clusters---adding 3,970 clusters over days~2--6, or 5,057 including the
1,087 additions already captured in the day~1 snapshot
(Figure~\ref{fig:coverage}b). Including a subsequent partial run brings
the final snapshot to 28,737 clusters and 62,700 ads, with 74.5\% of
clusters holding a single ad (Figure~\ref{fig:coverage}a). Rather than
indicating sparsity failure, this heavy tail reflects deliberate
bootstrapping: in long-tail categories where few ads qualify, admitting
a single verified winner gives retrieval a concrete structural anchor
until later daily logs accumulate recurring examples of the same pattern
(dates and inclusion rules in Appendix~\ref{app:protocol}).

\subsection{Inner Loop: Optimising the Planner}
\label{sec:inner-loop}

\keypoint{Each inner-loop stage solves the exact limitation left by the
previous one---moving from frontier-API distillation (SFT) to
Critic-gated preference alignment (DPO) and finally online group-wise
optimisation (GRPO)---while attributing rendered feedback strictly to
the policy's raw plan rather than validator repairs.}

To optimise $\pi_\theta$ from comparative rendered feedback in DPO and
online GRPO, we sample $N$ candidate plans per input $x$ and log every
stage from raw generation to evaluation: raw plan $y_i$, validated
instructions $e_i$, rendered grid $G_i$, Critic verdict
$c_i=f_\omega(G_i,P_0,\mathcal M)$ (checking the exact references cited
in $e_i$; Section~\ref{sec:quality}), and CTR reward
$s_i=r_\psi(G_i,P_0)$, forming the candidate set
\begin{equation}
\label{eq:candidate-set}
\mathcal C(x)=\bigl\{(y_i,e_i,G_i,c_i,s_i)\bigr\}_{i=1}^{N}.
\end{equation}
A subtle credit-assignment hazard arises here whenever validator $V$
edits a flawed draft. Suppose $y_i$ cites a valid image ID yet requests
an unseen viewing angle that $V$ quietly deletes before rendering:
training on the repaired instructions $e_i$ would reward the policy for
the validator's rescue, removing any incentive to generate grounded
plans natively. We therefore credit the rendered outcome $(c_i,s_i)$
back to the raw sampled plan $y_i$ while logging $e_i$ solely for
auditing what changed—ensuring $\pi_\theta$ optimises directly for
end-to-end performance under the active validation and rendering stack.

\subsubsection{Stage 1: Supervised Fine-Tuning from Frontier Teachers}
\label{sec:sft-init}

Our production workflow originally relied on frontier commercial APIs
such as \planteachers{}. Because their weights are closed, those models
can be tuned only via prompting and cannot internalise Quality Critic
verdicts or CTR rewards through gradient updates. Moving to a
self-hosted \plannerbackbone{} student removes this ceiling, and we
bootstrap it via sequence-level knowledge distillation
\citep{kim2016sequence} from those frontier teachers: given $(P,\mathcal M,R)$,
each teacher selects a layout, assigns references and drafts nine panel
prompts.

To prevent low-quality teacher drafts from seeding bad habits, we render
every teacher plan and filter the rendered grids through the Quality
Critic (Section~\ref{sec:quality}). For each accepted grid, we pair the
compact student input $x$ with its teacher plan $y^\star$ into
$\mathcal D_{\rm SFT}$ and minimise standard next-token cross-entropy:
\begin{equation}
\label{eq:sft}
\mathcal L_{\rm SFT}(\theta)
=-\mathbb E_{(x,y^\star)\sim\mathcal D_{\rm SFT}}
 \sum_{t=1}^{|y^\star|}\log\pi_\theta(y^\star_t\mid x,y^\star_{<t}).
\end{equation}
SFT rapidly teaches valid grid syntax and reference grounding---for
example, choosing which catalogue photo supports a close-up. However,
imitation learning alone sees only positive demonstrations and receives
no contrastive signal about \emph{which} of two feasible close-ups
renders more faithfully or attracts more clicks. Closing that gap
requires comparative feedback on the student's own rendered rollouts
(Sections~\ref{sec:dpo} and~\ref{sec:grpo}; dataset counts in
Table~\ref{tab:training-overview} and Appendix~\ref{app:planner}).

\subsubsection{Stage 2: Critic-Gated Direct Preference Optimisation}
\label{sec:dpo}

Given $\mathcal C(x)$ in~\eqref{eq:candidate-set}, we partition each
request's rendered candidates by Critic verdict. To teach the planner
to favour grids that are simultaneously commercially valid and
click-worthy, we admit a DPO pair only when the winning grid passes the
Critic and strictly outscores the losing rejected grid in CTR reward.
Requests where all candidates pass or all fail yield no pair; otherwise
we select the top-scoring passing candidate and the lowest-scoring
rejected candidate subject to
\begin{equation}
\label{eq:pair-rule}
w=\underset{i:\,c_i=\mathrm{pass}}{\arg\max}\ s_i,\qquad
l=\underset{i:\,c_i=\mathrm{reject}}{\arg\min}\ s_i,\qquad s_w>s_l.
\end{equation}
Each request contributes at most one pair, and ties or inversions where
a rejected grid outscores all passing grids are discarded. In the belt
example (Figure~\ref{fig:critic-pair}), rank~1 fails the Critic, so
rule~\eqref{eq:pair-rule} skips it and pairs rank~2 with rank~8; in the
blind-box toy example (Figure~\ref{fig:dpo-mushroom},
Appendix~\ref{app:planner}), rank~1 passes, pairing ranks~1 and~8.

\Needspace{7\baselineskip}
\paragraph{Guarding against intra-grid collapse.}
Whereas Section~\ref{sec:planning-diversity} promotes diversity
\emph{across} separate ads for one product, here we guard against
repetitive monotony \emph{within} the nine panels of a single preferred
grid. Pairs are filtered out if the preferred plan collapses onto a
single reference despite multiple usable merchant photos, or repeats
nearly identical visuals or copy across many panels---trimming 752
candidate pairs to 674 high-quality DPO pairs
(Appendix~\ref{app:planner}).

\paragraph{DPO objective.}
Initialising $\pi_\theta$ from the SFT checkpoint and freezing an
identical reference copy $\pi_{\rm ref}$, we minimise the DPO loss
\citep{rafailov2023dpo}:
\begin{equation}
\label{eq:dpo}
\mathcal{L}_{\mathrm{DPO}}(\theta)
 =-\mathbb{E}_{(y_w,y_l)}\!\left[
   \log\sigma\!\left(
     \beta\log\frac{\pi_\theta(y_w\mid x)}{\pi_{\mathrm{ref}}(y_w\mid x)}
     -\beta\log\frac{\pi_\theta(y_l\mid x)}{\pi_{\mathrm{ref}}(y_l\mid x)}
   \right)\right],
\end{equation}
where $\beta$ governs divergence from $\pi_{\rm ref}$. Although both
selection signals come from rendered pixels, gradients update only
$\theta$ and never pass through validator $V$ or the frozen generator.

\subsubsection{Stage 3: Online Group Relative Policy Optimisation}
\label{sec:grpo}

Critic-gated DPO dramatically improves both fidelity and preference, yet
it hits two structural limits: it trains offline on a static pool of
rollouts, and rule~\eqref{eq:pair-rule} produces no learning signal
whenever multiple candidates for a product all pass the Critic. Starting
from the DPO checkpoint, online GRPO overcomes both limits by sampling
fresh groups of $N=8$ plans from the current policy during training
(where \emph{online} denotes on-policy rollout sampling, requiring no
live ad traffic). Each rendered grid receives a continuous CTR reward
$r_i^{\mathrm{ctr}}=s_i$ and a binary quality indicator
$r_i^{\mathrm{critic}}=\mathbb{I}[c_i=\mathrm{pass}]$. Because raw CTR
scores and binary verdicts live on incompatible scales, we standardise
each signal $k\in\{\mathrm{ctr},\mathrm{critic}\}$ separately across the
group before combining them:
\begin{equation}
\label{eq:grpo}
A_i^{k}=\frac{r_i^{k}-\operatorname{mean}\!\bigl(r_{1:N}^{k}\bigr)}{\operatorname{std}\!\bigl(r_{1:N}^{k}\bigr)},
\qquad
A_i = \lambda\,A_i^{\mathrm{ctr}} + (1-\lambda)\,A_i^{\mathrm{critic}},
\end{equation}
with $\lambda=0.65$ for CTR reward and $1-\lambda=0.35$ for the Critic
(Appendix~\ref{app:planner}), setting $A_i^k=0$ whenever a signal has
zero group variance. This decomposition behaves cleanly in both regimes:
when all eight grids pass (or all fail), CTR differences continue
refining composition; when verdicts diverge, failing the Critic strips
advantage even from a high-CTR outlier. Using each signal's group mean
as its baseline avoids training a separate value network, reinforcing
positive-advantage plans under a clipped trust region relative to the
sampling policy \citep{shao2024deepseekmath} before drawing the next
on-policy batch.

\Needspace{8\baselineskip}
\subsubsection{End-to-End Planner Checkpoint Selection}
\label{sec:selection}

Selecting the best planner checkpoint across SFT, DPO and GRPO cannot
rely on training losses: next-token validation loss ignores rendered
visual fidelity, and DPO and GRPO objectives are not comparable across
stages. Unlike the Critic and CTR reward model---which can be scored
directly on their own predictions---the planner sits upstream of
validation, stochastic image synthesis and dual-judge evaluation. We
therefore select checkpoints by running the \emph{full end-to-end
pipeline} on a dedicated validation set of 177 products disjoint from
the 162 offline test requests, requiring consistent net-win-rate gains
above minimum Critic pass-rate and completion-rate thresholds
(metric denominators in Section~\ref{sec:exp-setup}).

Because image rendering is stochastic, a single pass per checkpoint is
noisy. In a dedicated variance-decomposition study rendering each plan
multiple times, inter-plan differences explained approximately 68.7\% of
reward variance while rendering randomness on the same plan accounted
for the remaining 31.3\%. To control both variance sources during
selection, we execute the entire plan-to-score pipeline independently
three times per candidate checkpoint and average every metric across
runs.
\Needspace{13\baselineskip}
\section{Experiments}
\label{sec:experiments}

Our evaluation follows a progressive verification chain designed to
confirm both proxy validity and real-world impact. First, because the
inner loop relies on learned judges, we test whether the Quality Critic
agrees with human consensus (Section~\ref{sec:exp-critic}) and whether
our unified CTR reward model reliably ranks ads across industries
(Section~\ref{sec:exp-reward}). Second, with both judges validated, we
benchmark the full \sysname{} system offline against our deployed
frontier-API production baseline (Section~\ref{sec:exp-e2e}). Third, we
hold decoding and rendering strictly fixed to dissect how SFT, DPO and
online GRPO each contribute to planner performance
(Section~\ref{sec:exp-training}). Fourth, to rule out proxy
over-optimisation, we measure live CTR against advertiser-created
nine-grid ads in WeChat Moments traffic (Section~\ref{sec:exp-online}),
before examining cross-placement generality and limitations
(Section~\ref{sec:limitations}).

\subsection{Datasets, Models and Metrics}
\label{sec:exp-setup}

Table~\ref{tab:training-overview} summarises the datasets, backbones and
evaluation suites across all three trained components. Throughout the
Critic and planner benchmarks, \emph{retail} refers to commercial
product ads, whereas the cross-industry CTR benchmark groups WeChat
Shop and general retail ads under \emph{e-commerce}. Full training
details appear in Appendices~\ref{app:planner}, \ref{app:critic-dims}
and~\ref{app:reward}.

\begin{table}[!htbp]
\centering\small\setlength{\tabcolsep}{6pt}
\caption{Training and evaluation data. The planner and Quality Critic
use separate weights. The same unified CTR reward model is used for
planner training and all offline evaluations in Section~\ref{sec:experiments}.}
\label{tab:training-overview}
\renewcommand{\arraystretch}{1.14}
\begin{tabularx}{\linewidth}{@{}>{\raggedright\arraybackslash}p{40mm}>{\hsize=1.02\hsize\raggedright\arraybackslash}X>{\hsize=0.98\hsize\raggedright\arraybackslash}X@{}}
\toprule
Component \& backbone & Training data and supervision & Evaluation \\
\midrule
Planner\newline \plannerbackbone &
4,566 teacher plans plus 69 for SFT validation; 674 DPO pairs;
8 new plans per GRPO group &
177 products for end-to-end checkpoint selection (disjoint from test);
162 retail test requests (157 system, 154 planner) \\
\addlinespace[5pt]
Quality Critic\newline \plannerbackbone &
GRPO on 204 examples from an SFT checkpoint (8 responses each); rewards
cover verdict, panel locations, explanation and format &
200 retail grids, 40 additional logo cases and an independent
48-grid holdout \\
\addlinespace[5pt]
Unified CTR Reward Model\newline \rewardbackbone &
6.462M ads for pointwise training; 2.238M groups for post-training
(2.288M pairs) &
12,462 held-out pairs across three industries \\
\bottomrule
\end{tabularx}
\end{table}

\paragraph{Data splits and matching.}
We checked held-out products against the available planner training
records by product ID and excluded held-out ads from both stages of
reward model training by creative ID. Visually similar items with
different IDs may occur in both training and evaluation data.
The 177 products reserved for planner checkpoint selection
(Section~\ref{sec:selection}) are disjoint from the 162 offline
evaluation requests. For the Quality Critic, the 204 GRPO training
examples are disjoint from the 200-grid retail benchmark, the 40
additional logo cases and the 48-grid independent holdout.

The system and planner comparisons draw on the same 162 retail
requests, one per product. We match products for which every
configuration in a comparison produced a complete grid and a valid
CTR reward score. This leaves 157 products for the system comparison
(Section~\ref{sec:exp-e2e}) and 154 for the planner comparison
(Section~\ref{sec:exp-training}).

\paragraph{Supervision and ground truth.}
The three components in Table~\ref{tab:training-overview} rely on
distinct supervision and evaluation signals. The Quality Critic is
supervised and evaluated against human annotations checked against
request metadata $P_0$ and panel references under four enforced
rejection criteria (Appendix~\ref{app:critic-dims}): its 204 GRPO
training examples carry human verdicts, defective-panel locations and
rationales, while on the 200-grid retail benchmark three reviewers
independently assessed every grid and jointly re-examined the 57
disagreements to decide the final labels (125 approved, 75 rejected).
The unified CTR reward model learns from and is evaluated against
observed clicks and impressions in live WeChat Moments delivery logs
(Appendix~\ref{app:reward}), using observed CTRs on ads matched by
advertiser and product both for training and as the ground-truth
ranking on the 12,462 held-out pairs. The planner is trained on
validator- and Critic-filtered teacher plans (SFT), Critic-gated CTR
preference pairs (DPO) and online rollouts scored by the frozen Critic
and CTR reward model (GRPO; Section~\ref{sec:inner-loop}); offline system
and planner comparisons use those same frozen models, whereas the
online study (Section~\ref{sec:exp-online}) measures live traffic CTR
directly.

\paragraph{Models and decoding.}
We hold the image generator, the GRPO-trained Quality Critic and the
unified CTR reward model fixed in both comparisons
(Sections~\ref{sec:exp-e2e} and~\ref{sec:exp-training}), ensuring that
all systems and planners are scored on the same scale as the production
baseline. Section~\ref{sec:exp-reward} evaluates this unified CTR reward
model across three industries. In the planner comparison, each planner
decodes one plan per product at temperature~0.

\paragraph{Metrics.}
Offline system and planner comparisons evaluate the Critic pass rate
and net win rate on matched products for which every configuration
returns a complete nine-panel grid and a valid CTR reward score.
The pass rate is the fraction of those grids for which the Critic
returns \textsc{pass} (Appendix~\ref{app:planner}). For
each pair, the unified CTR reward model gives a raw score difference
$\Delta s=s_{\rm candidate}-s_{\rm baseline}$. The candidate wins
if $\Delta s>0.9375$ and loses if $\Delta s<-0.9375$. We count
$|\Delta s|\leq 0.9375$ as a tie; Section~\ref{sec:exp-reward} and
Appendix~\ref{app:reward} verify the model's ranking accuracy above
this threshold. With $W$ wins, $T$ ties and $L$ losses, the net
win rate is $(W-L)/(W+T+L)$ expressed as a percentage. It measures
the model's preference. We report differences between rates in
percentage points (pp).

For the reward model benchmark, we measure strict pairwise accuracy
against delivery logs. A pair counts as correct only if the ad with
the higher observed CTR receives a strictly higher score. Tied scores
count as errors.

\subsection{Does the Quality Critic reliably detect defective ads?}
\label{sec:exp-critic}

\keypoint{On 200 retail grids, the GRPO-trained Quality Critic achieved
82.5\% accuracy and 74.8\% rejection F1 (+12.5\,pp and +14.8\,pp over
the stronger external baseline, GPT-5.6 Luna), maintained 74.9\% F1
with 40 added logo cases, and reached 0.912 ROC-AUC on a 48-grid
holdout.}

\paragraph{Grid verdicts and operating point.}
We compared the Critic against two external vision--language models on
the same 200 human-labelled retail grids (Table~\ref{tab:critic-models}).
The Critic correctly rejected 52 of the 75 defective grids and accepted
113 of the 125 approved ones. Its largest gain over the external
baselines is in rejection precision (81.3\% versus 60.0\% for
GPT-5.6 Luna, +21.3\,pp): only 12 of 125 acceptable grids (9.6\%) are
falsely rejected, limiting wasted rollouts and discarded training pairs,
while 23 of 75 defective grids (30.7\%) are missed. This operating
point favours precision over recall, leaving headroom where missed
defects are costlier.

Assessing fine-grained nine-grid fidelity is also
inherently noisy for humans: three reviewers agreed unanimously on
71.5\% of the 200 grids, with pairwise agreement of 78.5\%--82.5\%
(Fleiss' $\kappa=0.595$), though the Critic is scored against consensus
labels decided after joint re-examination of disagreements rather than
individual raters. Among the 75 rejected
grids, 72 contain product or interaction errors (criterion~\texttt{G}),
9 inaccurate information (\texttt{A}), 2 other visual defects
(\texttt{H}) and zero compliance violations (\texttt{C}; grids may
exhibit multiple defects). The benchmark therefore primarily evaluates
criterion~\texttt{G}, provides too few \texttt{A} and \texttt{H} cases
for per-criterion estimates, and does not measure recall on~\texttt{C}
(Appendix~\ref{app:critic-dims}).

\begin{table}[!htbp]
\centering\small
\caption{Grid-level decisions on 200 retail ads. Precision, recall and
F1 treat \textsc{reject} as the positive class (125 approved, 75
rejected).}
\label{tab:critic-models}
\begin{tabular*}{\linewidth}{@{\extracolsep{\fill}}lrrrr@{}}
\toprule
Model & Accuracy & Precision & Recall & Reject F1 \\
\midrule
Gemini 3.5 Flash & 68.5\% & 57.3\% & 62.7\% & 59.9\% \\
GPT-5.6 Luna & 70.0\% & 60.0\% & 60.0\% & 60.0\% \\
\textbf{Quality Critic (GRPO)} & \textbf{82.5\%} & \textbf{81.3\%} & \textbf{69.3\%} & \textbf{74.8\%} \\
\bottomrule
\end{tabular*}
\end{table}

\paragraph{Generalisation and panel localisation.}
Extending the 200-grid benchmark with 40 logo-fidelity cases (240 grids
total) yields 81.3\% accuracy and 74.9\% rejection F1, confirming stable
detection on brand-mark defects. On an independent 48-grid retail
holdout (21 rejected, 27 approved), the Critic achieves 87.5\%
accuracy, 86.4\% rejection F1 and 0.912 ROC-AUC
(Appendix~\ref{app:critic-dims}, Table~\ref{tab:critic-extra}); despite
the modest sample size, the high AUC indicates reliable ranking across
thresholds. On the same 48-grid holdout, the Critic reaches 80.2\% F1
for locating defective panels. Figure~\ref{fig:critic-check}G illustrates
how this helps a reviewer check the material of the pencils in panel~4
against the reference.

Held fixed across all downstream experiments, this high-precision
Critic serves as the quality filter for SFT, the rejection gate for DPO
(e.g., Figure~\ref{fig:critic-pair}) and the pass indicator in GRPO and
checkpoint selection (Sections~\ref{sec:sft-init}--\ref{sec:selection}).

\FloatBarrier
\subsection{Does one reward model rank ads reliably across industries?}
\label{sec:exp-reward}

\keypoint{The unified CTR reward model achieved 67.41\% strict pairwise
accuracy on 12,462 held-out ad pairs across e-commerce, gaming and
lead generation.}

Two factors complicate ranking. Observed CTRs are noisy when ads
receive few impressions, and the model lacks information about the
next viewer's browsing history (Section~\ref{sec:reward}).
AgenticGen reports 60.85\% pairwise accuracy on a different
benchmark~\citep{agenticgen}. We compare training configurations on
the same set of held-out pairs in Table~\ref{tab:reward-ablation}.

\paragraph{Two-stage training.}
Pointwise pre-training and group post-training prove complementary
across verticals: pointwise pre-training alone outperforms group
post-training alone on lead generation (70.51\% versus 69.14\%), whereas
the order reverses sharply on gaming (59.63\% versus 62.71\%). Combining
both stages captures both regimes, lifting overall accuracy to 66.54\%
(+1.92\,pp over pre-training alone and +0.55\,pp over post-training
alone).

\paragraph{Weighting ads with few impressions.}
Expanding training with low-exposure ad groups improves unweighted
overall accuracy from 66.54\% to 66.95\%, confirming that long-tail
traffic carries useful signal. However, naive impression-only weighting
hurts accuracy (dropping overall accuracy to 66.85\% and e-commerce by
1.30\,pp), because impressions alone ignore click-rate variance. By
contrast, estimating log-CTR uncertainty from both clicks and
impressions under a Jeffreys prior yields the strongest performance in
all three industries, pushing overall accuracy to 67.41\% (+0.46\,pp
above unweighted training on identical data, and +0.87\,pp above the
two-stage baseline).

\begin{table}[htbp]
\centering
\small
\setlength{\tabcolsep}{4pt}
\caption{Strict pairwise accuracy on the same 12,462 held-out pairs
using a fixed checkpoint for each configuration. $\Delta$ measures
the change in overall accuracy from the two-stage baseline (66.54\%).}
\label{tab:reward-ablation}
\begin{tabular}{@{}lrrrrr@{}}
\toprule
Training configuration & Overall & E-comm. & Gaming & Lead & $\Delta$ \\
\midrule
\multicolumn{6}{@{}l}{\emph{Block A: Two-stage training}} \\
Stage~1 only (pointwise pre-training) & 64.62\% & 71.42\% & 59.63\% & 70.51\% & $-1.92$\,pp \\
Stage~2 only (group post-training) & 65.99\% & 72.13\% & 62.71\% & 69.14\% & $-0.55$\,pp \\
Stage~1 $+$ Stage~2 (two-stage baseline) & 66.54\% & 72.60\% & 62.82\% & 70.49\% & Ref. \\
\midrule
\multicolumn{6}{@{}l}{\emph{Block B: Low-exposure groups and weighting in two-stage training}} \\
$+$ Low-exposure expansion (unweighted) & 66.95\% & 72.60\% & 63.59\% & 70.43\% & $+0.41$\,pp \\
$+$ Weighting by impressions alone & 66.85\% & 71.30\% & 63.61\% & 70.67\% & $+0.31$\,pp \\
$+$ Jeffreys uncertainty weighting (unified) & \textbf{67.41\%} & \textbf{72.78\%} & \textbf{64.10\%} & \textbf{70.95\%} & $+0.87$\,pp \\
\bottomrule
\end{tabular}
\end{table}

\FloatBarrier
\paragraph{Unified versus industry-specific models.}
Sharing one backbone across all three verticals sacrifices just 0.31\,pp
relative to the pooled accuracy of three dedicated industry specialists
(67.41\% versus 67.72\%): the unified model actually outperforms the
e-commerce specialist by 5.84\,pp while trailing the gaming and lead
generation specialists by only 0.70\,pp and 2.30\,pp, respectively
(Appendix~\ref{app:reward}, Table~\ref{tab:reward-vertical}).

\begin{figure}[!t]
\centering
\definecolor{rmbar}{HTML}{4A86D4}
\definecolor{rmhi}{HTML}{0F766E}
\definecolor{rmec}{HTML}{1055B3}
\definecolor{rmld}{HTML}{0F766E}
\definecolor{rmgm}{HTML}{C2410C}
\definecolor{rmgrid}{HTML}{CBD5E1}
\definecolor{rmink}{HTML}{334155}
\resizebox{\linewidth}{!}{%
\begin{tikzpicture}[x=1cm,y=1cm]
\node[font=\footnotesize\bfseries,color=rmink,anchor=west] at (0.0,4.55) {(a) Overall accuracy by score gap};
\foreach \pct/\yy in {40/0.00,50/0.65,60/1.30,70/1.95,80/2.60,90/3.25,100/3.90}{
  \draw[rmgrid,very thin,dashed] (0.55,\yy) -- (6.35,\yy);
  \node[font=\scriptsize,color=rmink,anchor=east] at (0.50,\yy) {\pct\%};
}
\draw[rmink,thin] (0.55,0.0) -- (6.35,0.0);
\draw[rmink,thin] (0.55,0.0) -- (0.55,4.10);
\draw[rmink!60,thin,dashed] (0.55,0.65) -- (6.35,0.65);
\fill[rmbar!60,rounded corners=1.5pt] (0.85,0.0) rectangle (1.55,0.831);
\node[font=\scriptsize\bfseries,color=rmink,anchor=south] at (1.20,0.86) {52.8\%};
\fill[rmbar!78,rounded corners=1.5pt] (1.90,0.0) rectangle (2.60,1.369);
\node[font=\scriptsize\bfseries,color=rmink,anchor=south] at (2.25,1.40) {61.1\%};
\fill[rmbar!92,rounded corners=1.5pt] (2.95,0.0) rectangle (3.65,1.958);
\node[font=\scriptsize\bfseries,color=rmink,anchor=south] at (3.30,1.99) {70.1\%};
\fill[rmec,rounded corners=1.5pt] (4.00,0.0) rectangle (4.70,2.964);
\node[font=\scriptsize\bfseries,color=rmec,anchor=south] at (4.35,2.99) {85.6\%};
\draw[rmink!50,densely dotted,semithick] (4.98,0.0) -- (4.98,4.05);
\fill[rmhi,rounded corners=1.5pt] (5.25,0.0) rectangle (5.95,3.253);
\node[font=\scriptsize\bfseries,color=rmhi,anchor=south] at (5.60,3.28) {90.0\%};
\node[font=\fontsize{6.2}{7.2}\selectfont,color=rmink,align=center,anchor=north] at (1.20,-0.06) {0--25\%};
\node[font=\fontsize{6.2}{7.2}\selectfont,color=rmink,align=center,anchor=north] at (2.25,-0.06) {25--50\%};
\node[font=\fontsize{6.2}{7.2}\selectfont,color=rmink,align=center,anchor=north] at (3.30,-0.06) {50--75\%};
\node[font=\fontsize{6.2}{7.2}\selectfont,color=rmink,align=center,anchor=north] at (4.35,-0.06) {75--100\%};
\node[font=\fontsize{6.2}{7.2}\selectfont\bfseries,color=rmhi,align=center,anchor=north] at (5.60,-0.06) {Top 10\%\\{\tiny $>0.9375$}};

\begin{scope}[xshift=7.4cm]
\node[font=\footnotesize\bfseries,color=rmink,anchor=west] at (0.0,4.55) {(b) Accuracy by industry};
\foreach \pct/\yy in {40/0.00,50/0.65,60/1.30,70/1.95,80/2.60,90/3.25,100/3.90}{
  \draw[rmgrid,very thin,dashed] (0.55,\yy) -- (6.35,\yy);
  \node[font=\scriptsize,color=rmink,anchor=east] at (0.50,\yy) {\pct\%};
}
\draw[rmink,thin] (0.55,0.0) -- (6.35,0.0);
\draw[rmink,thin] (0.55,0.0) -- (0.55,4.10);
\draw[rmink!60,thin,dashed] (0.55,0.65) -- (6.35,0.65);
\draw[rmink!50,densely dotted,semithick] (4.98,0.0) -- (4.98,4.05);
\draw[rmec,thick] (1.20,1.194) -- (2.25,1.819) -- (3.30,2.642) -- (4.35,3.366);
\draw[rmec,thick,dash pattern=on 2.6pt off 2.2pt] (4.35,3.366) -- (5.55,3.828);
\foreach \xx/\yy in {1.20/1.194,2.25/1.819,3.30/2.642,4.35/3.366,5.55/3.828}{
  \fill[rmec] (\xx,\yy) circle (1.9pt);
}
\node[font=\scriptsize\bfseries,color=rmec,anchor=west] at (5.64,3.86) {98.9\%};
\draw[rmld,thick] (1.20,0.892) -- (2.25,1.477) -- (3.30,2.299) -- (4.35,3.192);
\draw[rmld,thick,dash pattern=on 2.6pt off 2.2pt] (4.35,3.192) -- (5.55,3.418);
\foreach \xx/\yy in {1.20/0.892,2.25/1.477,3.30/2.299,4.35/3.192,5.55/3.418}{
  \fill[rmld] (\xx-0.065,\yy-0.065) rectangle (\xx+0.065,\yy+0.065);
}
\node[font=\scriptsize\bfseries,color=rmld,anchor=west] at (5.64,3.44) {92.6\%};
\draw[rmgm,thick] (1.20,0.697) -- (2.25,1.185) -- (3.30,1.578) -- (4.35,2.763);
\draw[rmgm,thick,dash pattern=on 2.6pt off 2.2pt] (4.35,2.763) -- (5.55,3.094);
\foreach \xx/\yy in {1.20/0.697,2.25/1.185,3.30/1.578,4.35/2.763,5.55/3.094}{
  \fill[rmgm] (\xx,\yy+0.08) -- (\xx-0.075,\yy-0.06) -- (\xx+0.075,\yy-0.06) -- cycle;
}
\node[font=\scriptsize\bfseries,color=rmgm,anchor=west] at (5.64,3.04) {87.6\%};
\fill[white,opacity=0.88] (0.72,3.15) rectangle (2.95,4.05);
\draw[rmec,thick] (0.82,3.88) -- (1.18,3.88); \fill[rmec] (1.00,3.88) circle (1.7pt);
\node[font=\scriptsize,color=rmink,anchor=west] at (1.24,3.88) {E-commerce};
\draw[rmld,thick] (0.82,3.58) -- (1.18,3.58); \fill[rmld] (0.94,3.52) rectangle (1.06,3.64);
\node[font=\scriptsize,color=rmink,anchor=west] at (1.24,3.58) {Lead};
\draw[rmgm,thick] (0.82,3.28) -- (1.18,3.28); \fill[rmgm] (1.00,3.35) -- (0.93,3.23) -- (1.07,3.23) -- cycle;
\node[font=\scriptsize,color=rmink,anchor=west] at (1.24,3.28) {Gaming};
\node[font=\fontsize{6.2}{7.2}\selectfont,color=rmink,anchor=north] at (1.20,-0.06) {0--25\%};
\node[font=\fontsize{6.2}{7.2}\selectfont,color=rmink,anchor=north] at (2.25,-0.06) {25--50\%};
\node[font=\fontsize{6.2}{7.2}\selectfont,color=rmink,anchor=north] at (3.30,-0.06) {50--75\%};
\node[font=\fontsize{6.2}{7.2}\selectfont,color=rmink,anchor=north] at (4.35,-0.06) {75--100\%};
\node[font=\fontsize{6.2}{7.2}\selectfont\bfseries,color=rmhi,align=center,anchor=north] at (5.55,-0.06) {Top 10\%\\{\tiny $>0.9375$}};
\end{scope}
\end{tikzpicture}%
}
\caption{Strict pairwise accuracy of the unified CTR reward model,
overall (a) and by industry (b). We sort 12,462 ad pairs into
quartiles by absolute score gap $|\Delta s|$. In (b), dashed lines
connect the highest quartile to a subset of that quartile comprising
the 10\% of all pairs with the largest gaps ($|\Delta s|>0.9375$,
1,245 pairs).}
\label{fig:reward-margin}
\end{figure}
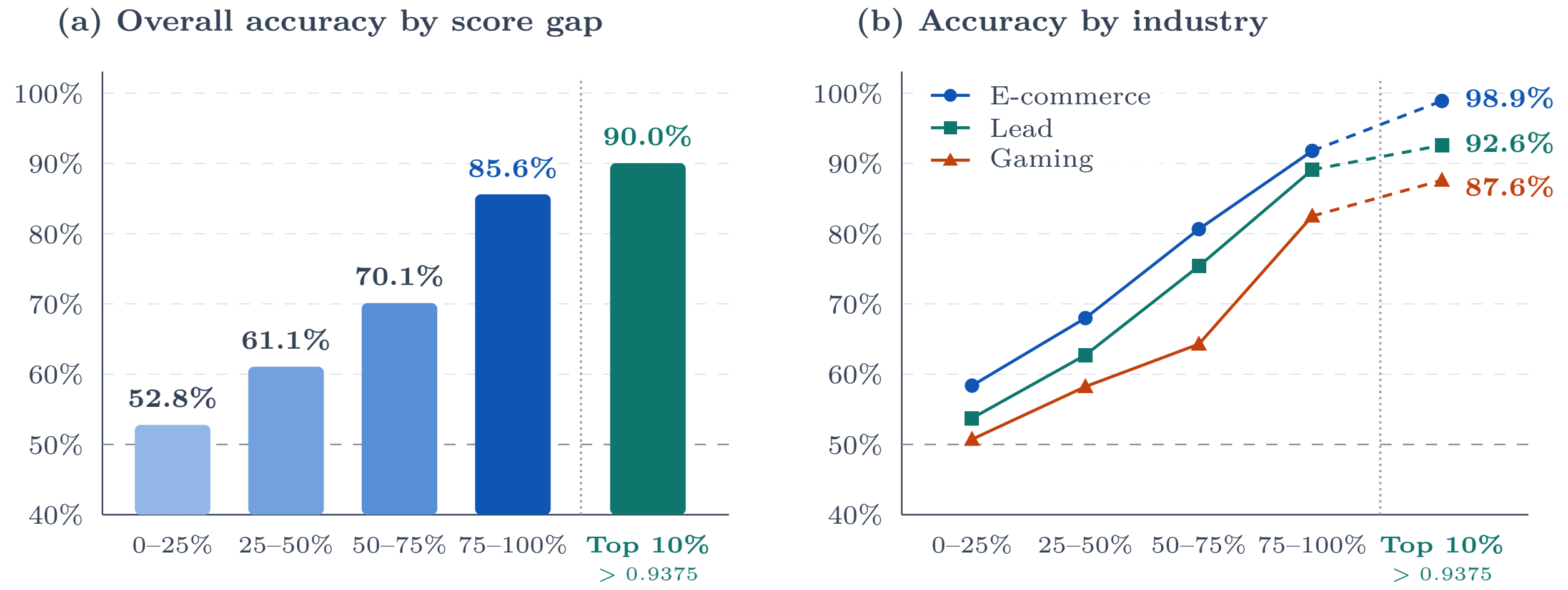

\paragraph{Calibration by score margin and tie threshold justification.}
Sorting all 12,462 held-out pairs into quartiles by absolute score gap
$|\Delta s|$ reveals clean monotonic calibration across every industry
(Figure~\ref{fig:reward-margin}): overall accuracy rises from 52.79\% in
the smallest-gap quartile to 85.60\% in the largest. On the top 10\% of
pairs with the widest margins ($|\Delta s|>0.9375$, 1,245 pairs),
accuracy reaches 90.04\% overall---and 98.9\% in e-commerce---providing
a direct empirical grounding for using $|\Delta s|\leq 0.9375$ as the
tie band in our offline planner benchmarks (cut-offs and industry
breakdown in Appendix~\ref{app:reward}).

\Needspace{10\baselineskip}
\subsection{Does joint planning outperform the production baseline?}
\label{sec:exp-e2e}

\keypoint{With both judges validated, we benchmark the complete system
offline on 157 matched retail products: our self-hosted 27B planner
improves the Critic pass rate by \systempassgap\,pp over the deployed
frontier-API production baseline and achieves a \systemnet{} net win
rate under the unified CTR reward model.}

To test whether dual-loop training enables a compact self-hosted model
to beat commercial frontier APIs in end-to-end production, we
reconstructed the production baseline from archived plans of our
deployed frontier-API workflow (powered by commercial models including
GLM, Luna, etc.; replay configurations in Appendix~\ref{app:planner})
and rendered all grids through the same \imagebackend{} backend. Across
the 162 test requests, 157 produced complete grids and valid CTR scores
under every configuration. The Critic accepted 135 of the 157 grids from
\sysname{}---an 85.99\% pass rate versus 80.25\% for the production
baseline---while the unified CTR reward model favoured \sysname{} on
68.79\% of comparisons against only 7.64\% losses (Table~\ref{tab:e2e}).
Thus, aligning a self-hosted \plannerbackbone{} planner directly to
rendered quality and click feedback outperforms prompt-engineered
frontier APIs on both axes simultaneously. To isolate how much of this
advantage stems from each inner-loop training stage rather than
system-level differences, we next hold decoding and rendering strictly
fixed across planner checkpoints (Section~\ref{sec:exp-training}).

\begin{table}[!htbp]\centering\small
\caption{Offline end-to-end comparison on 157 retail products.
W/T/L gives the win, tie and loss rates for \sysname{} against
the production baseline under the unified CTR reward model. We compute differences before rounding.}
\label{tab:e2e}
\setlength{\tabcolsep}{4pt}
\begin{tabular*}{\linewidth}{@{\extracolsep{\fill}}lrcr@{}}
\toprule
System & Critic pass & W/T/L & Net win rate \\
\midrule
Production baseline & 80.25\% & --- & --- \\
\sysname{} (GRPO) & 85.99\% & 68.79\% / 23.57\% / 7.64\% & \systemnet{} \\
\bottomrule
\end{tabular*}
\end{table}

\subsection{Does feedback on rendered grids improve the planner?}
\label{sec:exp-training}

\keypoint{Under fixed decoding and rendering on 154 retail products,
every inner-loop stage yields monotonic gains on both quality and click
preference, culminating in a \grpopass{} Critic pass rate (+\passgap\,pp
over the Qwen baseline) and a \grponet{} net win rate.}

We evaluate the SFT, DPO and GRPO checkpoints alongside the untuned
\plannerbackbone{} model (Qwen baseline) on the same 162 retail
requests, retaining the 154 products where all four planners produced
complete grids with valid scores. Each planner decodes one plan per
product at temperature~0 and is rendered and scored identically to
Table~\ref{tab:e2e}, pairing each trained checkpoint directly against
the Qwen baseline.

\begin{table}[!htbp]\centering\small
\caption{Nine-grid planning on 154 retail products. Critic pass is
the proportion of grids the Critic accepts. W/T/L gives
the percentages of wins, ties and losses against the Qwen baseline.
Ties count towards the denominator of the net win rate.}
\label{tab:training}
\setlength{\tabcolsep}{4pt}
\begin{tabular*}{\linewidth}{@{\extracolsep{\fill}}lrcr@{}}
\toprule
Planner & Critic pass & W/T/L & Net win rate \\
\midrule
Qwen baseline & 74.68\% & --- & --- \\
SFT & 78.57\% & 37.66\% / 38.31\% / 24.03\% & 13.64\% \\
DPO & 83.77\% & 59.09\% / 25.32\% / 15.58\% & 43.51\% \\
GRPO & 86.36\% & 68.83\% / 20.78\% / 10.39\% & 58.44\% \\
\bottomrule
\end{tabular*}
\end{table}

Table~\ref{tab:training} confirms the exact causal progression predicted
in Section~\ref{sec:inner-loop}. Critic-accepted grids climb
monotonically from 115 (Qwen baseline) to 121 (SFT), 129 (DPO) and 133
(GRPO)---a cumulative gain of \passgap\,pp, including +2.60\,pp from DPO
to GRPO. Preference outcomes follow an even steeper trajectory: against
the Qwen baseline, wins/ties/losses shift from 58/59/37 under SFT
(13.64\% net win rate) to 91/39/24 under Critic-gated DPO (+29.87\,pp in
net win rate, reflecting the first exposure to contrastive rendered
feedback) and further to 106/32/16 under online GRPO (+14.94\,pp beyond
DPO, confirming that separately normalised group advantages keep lifting
appeal even once most grids already pass the Critic). Because each
checkpoint renders once per product in this test, both metrics remain
subject to single-render stochasticity.

\FloatBarrier
\Needspace{8\baselineskip}
\subsection{Does \sysname{} lift CTR in live traffic?}
\label{sec:exp-online}

\keypoint{\onlineResult}

Offline gains on learned proxies always carry a risk of reward
over-optimisation unless verified on real shoppers. To test end-to-end
production impact directly, we deployed \sysname{} for two months of
continuous dual-loop operation---refreshing the creative library
$\mathcal K$ daily from platform logs while updating $\pi_\theta$ with
Critic and CTR feedback---and then evaluated live delivery across a
subsequent two-week observation window. Within each participating
campaign, an advertiser-created nine-grid ad set and an AI-generated
\sysname{} ad set ran in parallel under identical campaign settings. We
compute group CTR as total clicks divided by total impressions, and
report relative lift as the difference between the two group CTRs
divided by the advertiser-created baseline CTR.

Over the two-week window, \sysname{} delivered a \liveCTRlift{} relative
CTR lift over advertiser-created nine-grid ads. Because generated grids
were produced fully end to end and competed alongside human-authored
creatives inside the same campaigns, this result validates the combined
value of joint nine-grid planning, daily outer-loop library updates and
inner-loop dual-feedback RL, confirming that the offline gains in
Sections~\ref{sec:exp-e2e} and~\ref{sec:exp-training} translate to real
user engagement.

\Needspace{8\baselineskip}
\subsection{Placement Coverage and Limitations}
\label{sec:limitations}

\keypoint{Although our quantitative evaluation centres on retail
nine-grid ads, the same grounded planning paradigm extends naturally to
portrait, landscape and cross-industry placements.}

\begin{figure}[!htbp]
\centering
\includegraphics[width=\linewidth]{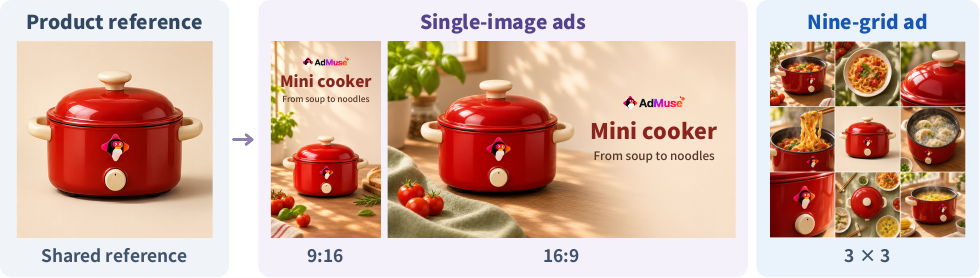}
\caption{Adapting a single product image to three placements.
The portrait and landscape ads follow layouts from the multi-task
fine-tuning experiment. The grid was composed separately. Scenes
with the lid off illustrate possible uses of the cooker. The reference
does not show its interior.}
\label{fig:shared-source}
\end{figure}

Adapting a single product photograph across multiple aspect ratios lets
advertisers bid on far more auction inventory. In
Figure~\ref{fig:shared-source}, the same electric cooker photo anchors a
portrait ad (headline above), a landscape ad (headline shifted right)
and a nine-grid ad (central hero shot ringed by close-ups, cooking
scenes and finished dishes).

\paragraph{Industry and placement coverage.}
To test generality beyond e-commerce grids, we jointly fine-tuned a
\plannerbackbone{} planner across eight supervised tasks: single-image
and nine-grid planning for each of retail, gaming and lead generation,
plus frame selection and scene generation for short dramas. In the
original experiment, the toy train ads shared one product reference, the
game ad reused existing artwork, and the patio and short-drama scenes
were generated from text alone. Figures~\ref{fig:product-teaser}
and~\ref{fig:shared-source} illustrate these formats with redrawn
artwork, while all quantitative metrics in this report reflect the
original experiments.

\paragraph{Limitations.}
Four caveats bound our conclusions. First, all quantitative benchmarks
in this report evaluate retail nine-grid ads rather than single-image
placements or non-retail verticals. Second, a single source photograph
can leave occluded details inherently unverifiable---such as the inside
of a closed electric cooker---limiting how aggressively an agent can
vary views without risking hallucination. Third, our offline planner
comparisons reuse the same frozen Critic and CTR reward model that
guided inner-loop training, so offline numbers could inherit shared
blind spots (a risk mitigated, though not eliminated, by our live
traffic validation). Fourth, while the live comparison ran for two weeks
after two months of dual-loop iteration under identical campaign
settings, shifts in audience composition and auction exposure allocation
across delivery windows can still influence observed CTR.
\Needspace{13\baselineskip}
\section{Conclusion}
\label{sec:conclusion}

A nine-grid ad is never just nine independent pictures: every panel must
justify its slot alongside the other eight while remaining faithful to
sparse merchant inputs and competitive in live auction traffic.
\sysname{} addresses this problem by decoupling \emph{creative planning}
from a \emph{frozen rendering backend} and coupling two feedback loops
across distinct timescales. By separating source-grounded claims in the
product brief from renderable references in the asset catalogue,
retrieving structural templates from platform delivery logs, and
verifying every panel before synthesis, the planner adapts proven grid
patterns to new products without fabricating unseen views. Meanwhile,
daily updates to the creative library expand non-parametric layout
knowledge immediately without retraining, while the inner loop refines
a self-hosted \plannerbackbone{} policy against rendered-grid verdicts
from the Quality Critic and relative scores from a unified CTR reward
model.

Across our four-step evaluation, every link in this design held up.
Both automated judges proved reliable against human consensus and
held-out delivery logs; offline across 157 matched retail products, the
self-hosted \sysname{} system surpassed the deployed frontier-API
production baseline by \systempassgap\,pp in Critic pass rate with a
\systemnet{} CTR net win rate; under fixed rendering across 154
products, SFT, Critic-gated DPO and online GRPO produced monotonic
gains, lifting Critic pass rate from \basepass{} to \grpopass{}
(+\passgap\,pp) and reaching a \grponet{} net win rate against the
untuned baseline. Crucially, these offline improvements carried over to
real users: \onlineResult{}

Looking ahead, extending controlled offline benchmarks and live traffic
evaluations beyond retail nine-grid campaigns---across single-image
placements, additional industries and richer multimodal assets---remains
an important next step for testing how broadly dual-loop creative
planning generalises.

\clearpage
\phantomsection\addcontentsline{toc}{section}{References}
\setlength{\bibsep}{0.95pt plus .2pt minus .18pt}

\clearpage
\setlength{\textfloatsep}{20pt plus 2pt minus 4pt}
\beginappendix
\section{Material Selection and Evidence for the Product Brief}
\label{app:assets}
This appendix details the preprocessing filters, visual deduplication
rules, ID mappings and optional gaming frame-selection steps supporting
Section~\ref{sec:material}.

\paragraph{Clip selection for frame extraction.}
For gaming grids, the optional tag-based selector considers the first
20 distinct clips in the upstream ad-spend order and selects up to five.
It visits image types in category-specific priority order. For each
uncovered type it takes the highest-ranked clip whose tags predict
that type, then marks all types predicted by the clip as covered. It
fills remaining slots from the same pool, favouring distinct tag
profiles, and passes the clips to frame extraction in their original
order. A predicted type may be absent from the frames sampled at
regular intervals. If the category or tags yield no usable match,
we bypass tag-based selection.

\paragraph{Filtering candidates.}
The default pipeline discards images whose decoded width or height
is below 400 pixels. It removes duplicate URLs before image analysis.
If at least two unique
URLs remain, the visual deduplication service computes a global DINOv3
ViT-B/16 embedding \citep{simeoni2025dinov3} and an SSCD descriptor
\citep{pizzi2022sscd} for each image. With $\mathbf g_i$ and $\mathbf d_i$
denoting the respective $\ell_2$-normalised descriptors, the score is
\[
  s_{\mathrm{dup}}(i,j)=0.6\,\mathbf g_i^{\top}\mathbf g_j
         +0.4\,\mathbf d_i^{\top}\mathbf d_j .
\]
The service processes decoded images in input order, keeping the first
valid image and rejecting any later image whose highest score against a
retained image exceeds $0.83$. We use the default weights and threshold.
If the service fails or returns no usable images, we use exact URL
matching alone. An alternative path checks MD5 matches after image
understanding and can compare captions and perform pairwise
vision-language review. When too few references remain for a gaming grid,
a greedy rule can restore candidates based on Hamming distances between
difference hashes (dHash). Restored images
still undergo the remaining checks.

\paragraph{Tracing evidence and references.}
The image analysis service reuses cached descriptions. On a cache miss,
one configuration routes selected requests to a self-hosted image variant
of DeepSeek-V4.1-Flash, with the default VLM API as a fallback.
For product understanding, the model receives image summaries and a
separate block of transcribed text keyed by source image. It also receives
available fields from $P_0$ such as the title, category, price and ad copy.
The lightweight prompts ask for one source per extracted claim and
preserve the image URL when the evidence comes from a transcription.
For instance, a brand explicitly printed on the package can fill a
missing brand field. We treat this value as an attribute extracted
during product understanding.

Source IDs trace evidence to the annotated candidates in
$\widetilde{\mathcal M}$, whereas the planner refers to retained images
in $\mathcal M$ by their request-specific IDs (mapped one-to-one to
source IDs). The system resolves these IDs to URLs for rendering, and
the Critic reconstructs the panel-to-reference mapping from the URLs.

\paragraph{Illustrative counts.}
Table~\ref{tab:material-funnel} illustrates how candidate filtering
narrowed a pool of 33 sampled frames to 17 in a representative gaming
request.
\begin{table}[!htbp]
\centering
\small
\caption{Frames retained at each step for one gaming request.}
\label{tab:material-funnel}
\begin{tabular}{lr}
\toprule
Step & Frames remaining \\
\midrule
Initial uniformly sampled candidates & 33 \\
Deduplication & 30 \\
Frame selection & 24 \\
Image exposure check & 17 \\
\bottomrule
\end{tabular}
\end{table}
\FloatBarrier
\section{Creative Library and Evidence for Design Recommendations}
\label{app:protocol}
This appendix documents the screening formulas, pattern representation,
clustering and retrieval procedures, library coverage counts and Deep
Research analysis tools underlying Sections~\ref{sec:insight},
\ref{sec:extensions} and~\ref{sec:outer-loop}.

\subsection{Ad Screening and Representation}
Table~\ref{tab:insight-records} distinguishes the delivery snapshots,
the annotation study and the retrospective analysis. We report aggregate
statistics only. The underlying ads and delivery logs are not distributed
with this report.

\begin{table}[!htbp]
\centering\small
\caption{Nine-grid data used for different analyses in 2026. Snapshots can overlap, so their counts cannot be added.}\label{tab:insight-records}
\renewcommand{\arraystretch}{1.12}
\begin{tabularx}{\linewidth}{@{}>{\raggedright\arraybackslash}p{33mm}>{\raggedright\arraybackslash}p{30mm}>{\raggedright\arraybackslash}X@{}}
\toprule
Source & Scope & Use \\
\midrule
Screening & 26 Oct and 6 Dec & 99,860 and 74,939 records, respectively. The October snapshot also includes visual annotations.\\
Pattern labels & November & 225 expert-reviewed pools for evaluating clustering.\\
Creative library & 7 Dec & 62,700 ads in 28,737 clusters for reporting coverage.\\
Attribution pilot & August & 393 high- or low-performing ads for a separate analysis.\\
\bottomrule
\end{tabularx}
\end{table}

\paragraph{Screening.}
We compare ads over a 14-day window within each combination of format,
placement, fourth-level category and lifecycle stage. Let $k_i$ and $n_i$
denote clicks and impressions for ad $i$ in group $g$. We define its
raw CTR, the pooled group CTR, a ranking score and a screening margin as

\[
 p_i=\frac{k_i}{n_i},\qquad
 p_g=\frac{\sum_{j\in g}k_j}{\sum_{j\in g}n_j},\qquad
 \widetilde p_i=\frac{k_i+\alpha_g p_g}{n_i+\alpha_g},\qquad
 e_i=1.64\sqrt{\frac{p_i(1-p_i)}{n_i}}.
\]

Let $q_g$ be the 20th percentile of impression counts in group $g$.
We require $n_i\ge\max(1500,q_g)$ and set $\alpha_g=\min(2000,\max(800,q_g))$.
We require at least ten eligible ads before applying the advertiser
cap. For each known advertiser, we normally keep the three ads with
the highest $\widetilde p_i$. Subject to rank and quota
limits, high performers satisfy $p_i-e_i\ge p_g$ and low performers
satisfy $p_i+e_i\le p_g$. We identify low performers only in groups with at least 30 retained
ads. A separate quota permits ads with at least 50 clicks and conversion
rates roughly in the top decile to qualify regardless of the advertiser
cap. We use low performers for comparison and unlabelled examples as
visual references.

\paragraph{Measuring panel roles.}
Of the 106 fields, 43 describe the whole grid, 20 describe a panel and
43 describe an element. The 89 categorical fields allow 885 values in
total. The other 17 accept free text. Let $B_{irc}$ contain the measured
boxes for role $r$ in panel $c$ of ad $i$, with panel area $A_c$.
For a given relation, let $G_1,\ldots,G_K$ be the groups of panels
linked by that relation. We measure area share and panel coverage as

\[
 a_{irc}=\frac{\operatorname{area}\bigl(\bigcup_{u\in B_{irc}}u\bigr)}{A_c},
 \qquad
 v_i=\frac{\bigl|\bigcup_{\ell=1}^{K}G_\ell\bigr|}{9}.
\]

Taking the unions prevents double-counting overlapping areas or panels.
For example, a repeated view confined to panels 1, 5 and 9 gives
$v_i=3/9$. These fields let us retrieve a spatial arrangement even if
the product and palette change.

\subsection{Pattern Induction and Online Retrieval}
\paragraph{Offline clustering study.}
Experts grouped 2,706 ads in 225 pools, yielding 18,278 pairs.
Within a pool, pairs in the same annotated group are positive and all
other pairs are negative. We excluded 354 pairs with incomplete visual
measurements from fitting, leaving 17,924 pairs, but kept the ads for
evaluation. Gradient-boosted trees score pairs using semantic fields,
layout, cross-panel relations and image embeddings. We use rules to assign ads to pattern
families. To merge clusters within a family, we use the mean similarity
of all pairs spanning the two clusters. Across families we use the
minimum similarity, so a single strong match cannot justify a merge.

In five-fold cross-validation we held out entire pools and kept known
linked materials in the same fold. The model with pair weights and
embedding interaction features achieved $B^3$ precision of 94.79\%, recall of 90.91\%
and F1 of 92.81\%, compared with 92.27\% F1 for the base representation.
Because this offline candidate fell short of the 95\% deployment
threshold for both precision and F1, it remained offline; the coverage
statistics below reflect the deployed creative library.

\paragraph{Retrieval.}
We score each candidate in a batch against the product brief $P$
using the candidate's description. We withhold each candidate's delivery
metrics from the scorer. By default, we return up to two candidates with scores
of at least 0.5. If too few qualify, we broaden the category step by step
until enough qualify or we reach the search limit. An optional filter uses $P$ to exclude incompatible patterns. The planner checks
individual panel assignments against the reference images. We exclude
expired seasonal references and can add curated templates for an exact
campaign match.

\paragraph{Counting coverage.}
Figure~\ref{fig:coverage}a summarises the final library snapshot on
7 December 2026: grouping all 5,190 full category paths by their first
level yields 221 top-level categories covering 62,700 ads in 28,737
clusters. We count each cluster once; single-ad clusters count towards
coverage, although one ad cannot establish that a layout recurs.
Daily additions in Figure~\ref{fig:coverage}b cover the six complete
daily ingestion runs from 1 to 6 December 2026 (adding 3,970 clusters
across days~2--6, or 5,057 in total when counting the 1,087 additions
already included in the day~1 snapshot of 24,699 clusters, reaching
28,669 clusters on day~6). On 7 December, only 237 of 2,055 incoming ads had usable
annotations and measurements (adding 68 clusters to reach the 28,737
final snapshot), so that partial day is omitted from the daily-addition
bar chart to avoid distorting the daily rate.

\subsection{Deep Research for Template Selection and Adaptation}
\label{app:dr}
The Deep Research (DR) prototype helps the planner choose a template and decide which
features to retain (Section~\ref{sec:extensions}). For example, DR compares
ads served under similar conditions to assess whether numbers in the copy
are associated with higher CTR. It selects analyses from
Table~\ref{tab:insight-tools} as evidence accumulates. If no suitable
comparison is available or the tool budget runs out, DR can request
more information or withhold a performance claim.

\begin{table}[!htbp]
\centering\small
\caption{How the DR prototype chooses an analysis. Each result informs the next decision. A request need not use all five tools.}\label{tab:insight-tools}
\renewcommand{\arraystretch}{1.12}
\begin{tabularx}{\linewidth}{@{}>{\raggedright\arraybackslash}p{30mm}>{\raggedright\arraybackslash}p{39mm}>{\raggedright\arraybackslash}X@{}}
\toprule
Analysis & When to use it & What the output can establish \\
\midrule
Marginal contrast & Comparable ads are available & Differences in feature prevalence or CTR suggest hypotheses. Other features may explain the gap.\\
Model attribution & At least 100 comparable records & SHAP identifies features that contribute to a model prediction \citep{lundberg2017shap}. These contributions do not establish what an edit would change.\\
Joint fit & Candidate features co-occur & Impression-weighted Lasso estimates conditional associations among the measured features \citep{tibshirani1996regression}.\\
Resampling & The fit retains a feature & Selection frequency across bootstrap samples measures stability under resampling. It is not a confidence level.\\
Confounding check & An association persists & Differences in delivery or audience composition can restrict the comparison. Passing this check does not establish causality \citep{algorithmcreative2026,rubin1974estimating}.\\
\bottomrule
\end{tabularx}
\end{table}

\paragraph{Joint estimation and stability.}
For measured features $x_i$ and observed CTR $p_i$, we fit coefficients
$\beta$ with an unpenalised intercept $\beta_0$ and penalty $\lambda$.
We estimate how often feature $j$ survives across $B$ bootstrap fits
using a numerical tolerance $\varepsilon$.

\[
 \min_{\beta_0,\beta}\;
 \frac{\sum_i n_i (p_i-\beta_0-x_i^\top\beta)^2}{2\sum_i n_i}
 +\lambda\lVert\beta\rVert_1,\qquad
 u_j=\frac{1}{B}\sum_{t=1}^B\mathbf{1}\{|\hat\beta_j^{(t)}|>\varepsilon\}.
\]

\paragraph{Retrospective analysis.}
Of 393 ads (204 high performers and 189 low performers), we used 232
for fitting and held out 161 for inspection. We selected 40 of 389
features on the training set and drew 30 bootstrap samples. In the held-out data, the mean share of copy
containing numbers was 38.0\% in the high group and 63.4\% in the low group. Its
coefficient shrank to zero in the joint fit. The raw difference alone
cannot justify removing numbers, and a zero coefficient leaves the
effect of editing the copy unknown. Because dates overlapped across
splits and one asset fingerprint appeared in both, this retrospective
analysis illustrates how to interpret such signals rather than
establishing whether the findings generalise to future ads.

\paragraph{Seasonal and topical adaptations.}
DR searches external sources for holidays and trends relevant to the product
category. For the Mid-Autumn Festival, the planner might retain a
product-focused layout and add a moonlit backdrop or a festive headline.
External ads can suggest layouts. Only comparable internal delivery records
inform CTR estimates. The brief records the basis and scope of each
recommendation and flags conflicting evidence. Replay uses only sources
available at the time of the request.
\FloatBarrier
\Needspace{11\baselineskip}
\section{Planning Diversity and Prompt Optimisation}
\label{app:planning}
This appendix details the candidate-pool diversity study, automatic
prompt optimisation and prompt-compression measurements referenced in
Section~\ref{sec:extensions}.

\paragraph{Candidate pool construction.}
For each of the three proposals in Section~\ref{sec:extensions}, the
planner records twelve design attributes, including the concept,
panel roles, human interaction, visual style and the arrangement of
text and images. Two proposals count as duplicates only if they use
the same example, layout, reference assignments and panel treatments.
The CTR-guided variant supplies written advice on layout and copy
drawn from past ads in the same category. The CTR reward model
scores a grid only after rendering.

\paragraph{Diversity across grids for the same product.}
For each product we generate $n=3$ ads and compare all three pairs.
The Diversity Judge scores each dimension as 1 for a clear difference,
0.5 for a partial difference and 0 for equivalent ads. A paraphrase or
minor crop alone scores 0. For retail ads we compute a weighted score
for each pair at three levels, covering 17 dimensions in total.
At the strategy level $D_{\mathrm{strat}}$, the
Diversity Judge uses the strategy record and example to compare concept, selling
point, angle and visual approach (0.40, 0.25, 0.20, 0.15). At the plan
level $D_{\mathrm{plan}}$, it compares roles, subject relationships, framing, scene,
information, references and copy in the structured plans (0.30, 0.15,
0.15, 0.12, 0.10, 0.10, 0.08). At the output level $D_{\mathrm{out}}$, it compares
concept, composition, subject, setting, style and information layout in
the rendered grids (0.30, 0.20, 0.15, 0.15, 0.10, 0.10). Within each
level, the weights follow the order listed. The first dimension is the
anchor. If the pair is equivalent on that dimension, the score for that
level cannot exceed 0.5. Averaging the three pairwise scores at each
level gives $D_{\mathrm{strat}}$, $D_{\mathrm{plan}}$ and $D_{\mathrm{out}}$. We combine these means to obtain the
effective number of distinct ads.
\begin{equation}
  N_{\mathrm{eff}} = 1 + (n - 1)\,\bigl(0.25\,D_{\mathrm{strat}} + 0.35\,D_{\mathrm{plan}} + 0.40\,D_{\mathrm{out}}\bigr) \in [1.0, 3.0].
  \label{eq:effective-diversity}
\end{equation}
Table~\ref{tab:planning-diversity} compares methods on matched inputs.
For retail ads we use the same Diversity Judge for independent
planning and both candidate pools. The earlier cluster selection
experiments used a different version and serve only as context. For each
input, we compare the mean raw CTR reward over three attempts with the
baseline mean for that input. A difference strictly greater than $0.9375$ in either
direction ($|\Delta s|>0.9375$) counts as a win for the higher-scoring method. Smaller or equal
differences count as ties. No comparison fell exactly on the threshold. All three pairs contribute to the diversity
score, even if a grid fails the Critic. We compute 95\% confidence
intervals using the percentile method with 10,000 bootstrap samples.
We resample matched inputs and keep all three grids for each method
together.

\paragraph{Diversity results.}
Relative to independent planning, the unguided pool increased the mean
effective number of distinct ads by 1.07 (95\% confidence interval $[0.92,1.22]$)
and the guided pool by 0.91 ($[0.76,1.05]$). Both pools scored higher
on average at all three levels. Their respective net win rates under
the unified CTR reward model were 0.0\% and 15.1\%. For each pool,
the 95\% intervals for the differences in Critic pass rate and net
win rate relative to independent planning both included zero.
The pools differ in both prompt wording and sampling constraints,
so this comparison does not isolate the effect of CTR guidance. The products used to derive
the guidance may overlap with the evaluation set.

For gaming ads, a separate Diversity Judge assesses the variety of
gameplay shown. We omit the retail Critic from this evaluation. The reward model favoured independent
planning over the candidate pool at every tie threshold tested.
Lead-generation ads were not included in this diversity study.

\begin{table}[!htbp]
\centering
\caption{Diversity over three attempts per product. Each retail method produced
159 grids for 53 inputs, and each gaming method produced 150 grids
for 50 inputs.
W/T/L gives the percentages of the 53 retail comparisons in which the
CTR reward model favoured the method, scored a tie or favoured the
baseline. A dash marks an unreported value.}
\label{tab:planning-diversity}
\footnotesize\setlength{\tabcolsep}{3.2pt}\renewcommand{\arraystretch}{1.15}
\begin{tabularx}{\linewidth}{@{}>{\raggedright\arraybackslash}X l r r c@{}}
\toprule
Strategy & Sampling & $N_{\rm eff}$ & Critic pass & W/T/L (\%) \\
\midrule
\multicolumn{5}{@{}l}{\textit{Retail}}\\
Independent planning & With replacement & 1.52 & 71.1\% & Baseline \\
Random clusters & Without replacement & 2.16 & 68.6\% & --- \\
Strategy buckets & Without replacement & 2.31 & 71.7\% & --- \\
Multi-cluster selection & Without replacement & 2.35 & 71.1\% & --- \\
Conditional ranking & Without replacement & 2.33 & 71.1\% & --- \\
Unguided pool & One per pool & \textbf{2.59} & 74.2\% & 32.1 / 35.8 / 32.1 \\
CTR-guided pool & One per pool & 2.43 & \textbf{76.7\%} & 43.4 / 28.3 / 28.3 \\
\midrule
\multicolumn{5}{@{}l}{\textit{Gaming}}\\
Single prompt & With replacement & 1.75 & --- & Baseline \\
Candidate pool & One per pool & \textbf{2.38} & --- & --- \\
\bottomrule
\end{tabularx}

\end{table}

\paragraph{Automatic prompt optimisation.}
We use the full optimised instructions for API calls, including the
collection of teacher plans. We compress these instructions for student
training and inference. Before rendering, we compare successive versions
of the planning instructions
\citep{pryzant2023protegi,yang2024opro,yuksekgonul2024textgrad,opsahl2024miprov2}.
Nine checks cover pattern fit, fidelity to the example, layout execution,
panel fit, reference selection, subject fidelity, feasibility,
interaction and copy. As gains diminish or more examples regress, we
reduce the proportion of characters that can change in each round from
60\% to 30\% and eventually to about 3\%. We test for interactions between two rules in a $2\times2$
factorial design by removing each rule separately and both together. Consolidating 16 previous edits shortened a
lead-generation prompt from 49,592 to 24,786 characters.

\paragraph{Input and output length.}
We retain the example, facts from the product brief $P$ and any
captions and recognised text in the asset catalogue $\mathcal M$
\citep{jiang2023llmlingua}. We reduce each example from 51 fields to
13--16 and use one line per catalogue entry. Of 162 requests, 160 had
complete prompts. The fixed prefix shrank from 28,269 to 8,756
characters and mean prompt length fell from 62,115 to 23,474 characters,
relative reductions of 69.03\% and 62.21\%, respectively. To shorten the output, we omit
intermediate reasoning and rewrite only panels with conflicts.
The first stage produced 1,775 tokens, down from 3,721,
and the second produced 288, down from 2,812.
\FloatBarrier
\Needspace{11\baselineskip}
\section{Nine-Grid Planner Training and Evaluation}
\label{app:planner}
This appendix specifies the training splits, DPO diversity filtering,
GRPO training configuration and production-baseline replay breakdown
supporting Sections~\ref{sec:inner-loop}, \ref{sec:exp-e2e}
and~\ref{sec:exp-training}.

\paragraph{Data and splits.}
We collect plans from production API calls to teachers including
\planteachers{}. We render each plan and retain it if the resulting
grid passes the Critic's checks. We use the resulting
4,566 training examples and 69 validation examples for supervised
fine-tuning of \plannerbackbone{}. Each example pairs the teacher's plan with the input
$x=(P,\mathcal M,R)$ comprising the product brief, asset catalogue
and candidate layouts. The 69 validation examples track the next-token
loss during supervised fine-tuning only. Checkpoint selection across
all three stages instead uses the separate set of 177 products in
Section~\ref{sec:selection}.

Of the 4,136 products sampled for DPO, 1,098 had complete candidate
records and 800 of these had both an accepted and a rejected grid.
The pairing rule in Section~\ref{sec:dpo} yielded 752 pairs of plans.
We screened the preferred examples for repetition within each grid.
In 29 plans, all nine panels used a single reference image. The
merchant supplied multiple images in 28 of these cases. The remaining
case also met the visual similarity criterion below.
We compared all 36 pairs of panels within each preferred grid.
We flagged a grid if at least 18 panel pairs had a visual cosine
similarity of 0.90 or higher (58 cases) or if at least as many had
a text trigram Jaccard similarity of 0.65 or higher (seven cases).
The criteria overlapped. In total, we removed 78 distinct pairs of
plans, leaving 674 for DPO.

\begin{figure}[!t]
\centering
\includegraphics[width=\linewidth]{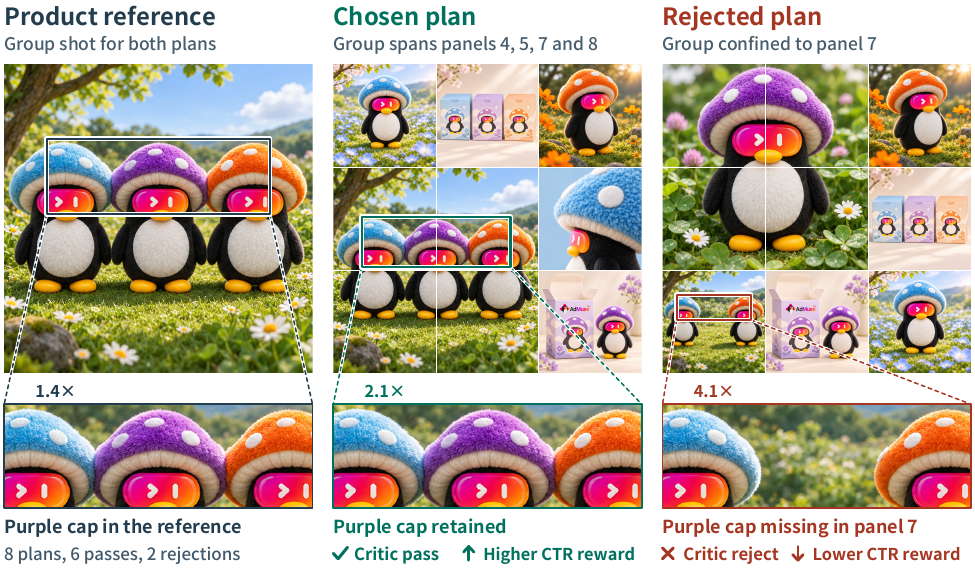}\par
\includegraphics[width=\linewidth]{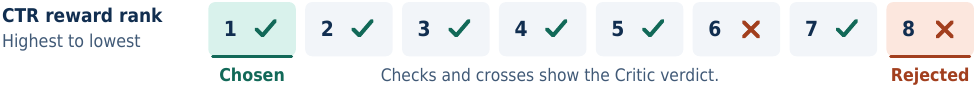}
\caption{The blind-box DPO pair redrawn with plush penguins in mushroom
caps. From left to right, the insets enlarge the caps in the reference
group, the group shot spanning panels~4, 5, 7 and~8 in the preferred
grid, and panel~7 of the rejected grid, where the purple cap is missing.
The strip below preserves the original CTR reward ranking and Critic
verdicts for all eight plans, with highlighted endpoints marking the
selected pair.}
\label{fig:dpo-mushroom}
\end{figure}

Figure~\ref{fig:dpo-mushroom} illustrates Equation~\eqref{eq:pair-rule}
with a blind-box toy assortment. Six of the eight grids passed the
Critic, including the highest-scoring one. The rule paired the plans
ranked first and eighth. Both required a purple variant in the group
shot. The preferred plan gave the group four panels (4, 5, 7 and~8)
and retained the purple variant. The rejected plan confined the group
to panel~7, where the purple variant was missing despite appearing
prominently elsewhere in the grid.

\paragraph{Objective and configuration.}
All three stages share an input format. SFT trains the planner to
reproduce the teacher's plans. DPO learns the ordering within each pair
using the SFT checkpoint as the reference model. GRPO starts from the DPO
checkpoint and uses 32 GPUs for parameter updates and a separate pool
of 32 NVIDIA H100 GPUs for sampling. We sample eight plans per request at a temperature of 0.8 and reduce the
learning rate from $2\times10^{-6}$ to $1\times10^{-6}$. Only complete
groups contribute to updates. For each group, we normalise the raw CTR reward
$s_i$ and the binary Critic pass indicator separately. We assign
weight $\lambda=0.65$ to the former and 0.35 to the latter
(Section~\ref{sec:grpo}).

\paragraph{Production baseline.}
For Table~\ref{tab:e2e}, we replayed archived plans from two online
configurations (Luna and GLM) and rendered all grids with \imagebackend{}.
Of 162 requests, 157 products yielded complete grids and valid CTR
reward scores across all configurations. On these 157 matched products,
the Critic accepted 112 grids (71.34\%) for Luna, 140 grids (89.17\%)
for GLM and 135 grids (85.99\%) for \sysname{}. One \sysname{} grid
returned no Critic verdict; we kept this grid in the denominator and
counted only explicit passes in the numerator.

\Needspace{6\baselineskip}
Comparing the same \sysname{} grid with each replayed configuration
under the tie threshold ($|\Delta s|>0.9375$), \sysname{} recorded
100 wins, 45 ties and 12 losses (56.05\% net win rate) against Luna,
and 116 wins, 29 ties and 12 losses (66.24\% net win rate) against GLM.
Pooling both replayed configurations across all 314 paired comparisons
yields the production-baseline figures in Table~\ref{tab:e2e}: 252/314
Critic passes (80.25\%) and 216 wins, 74 ties and 24 losses for
\sysname{} (68.79\% / 23.57\% / 7.64\%, or a 61.15\% net win rate).

\paragraph{Planner comparison.}
Table~\ref{tab:training} compares each trained planner with the Qwen
baseline on the 154 products with scores for all four planners. This
comparison and the end-to-end evaluation use the same 162 requests
and the same grids from the GRPO run.
\FloatBarrier
\Needspace{15\baselineskip}
\section{Quality Critic Training and Evaluation}
\label{app:critic-dims}
This appendix details the GRPO training setup, reward formulation,
human review protocol, evaluation sets and reference-layout ablation
for the Quality Critic in Sections~\ref{sec:critic}
and~\ref{sec:exp-critic}.

\paragraph{Training.}
Initialised from an SFT checkpoint, we trained the Quality Critic with
GRPO for one epoch on 204 examples.
For each example we sampled eight responses at temperature~1.2 and
top-$p$~0.95. We normalised rewards within each group and made 34
updates with a learning rate of $10^{-6}$ and a KL penalty coefficient
of 0.04. These 204 training examples are disjoint from the 200-grid
retail benchmark, the 40 additional logo cases and the 48-grid
independent holdout. We held the resulting checkpoint fixed for all evaluations
in Sections~\ref{sec:exp-critic}, \ref{sec:exp-e2e} and~\ref{sec:exp-training}.

\paragraph{Reward components.}
The reward weights were 0.40 for the probability assigned to the
human verdict, 0.32 for panel localisation, 0.20 for the explanation
and 0.08 for a valid response format. A malformed response received
zero. When the verdict was correct, we scored localisation by the
Jaccard similarity of the predicted and annotated sets of defective
panels, with a score of one for two empty sets. An incorrect verdict
earned no localisation credit. A text model (Qwen3-4B-Instruct-2507)
compared the predicted rationale with the reviewer's explanation.
Only this scoring step had access to the full reference rationale.

\paragraph{Human review.}
Three reviewers divided the 200 retail grids among themselves, then
reviewed one another's assignments so that all three assessed every
grid. They agreed unanimously on 143 grids (71.5\%), with pairwise
agreement ranging from 78.5\% to 82.5\% (Fleiss'
$\kappa=0.595$~\citep{fleiss1971kappa}), reflecting the difficulty and
subjectivity of fine-grained visual fidelity review. For the 57 grids
where the three annotations differed, all three reviewers jointly
re-examined each grid to decide the final label, yielding 125 approved
and 75 rejected grids.
The Critic checks each panel against $P_0$ and the references used to
render it (Section~\ref{sec:critic}). Table~\ref{tab:critic-dims}
lists the ten criteria and the four that can trigger rejection.

\begin{table}[!htbp]
\centering
\footnotesize
\setlength{\tabcolsep}{4pt}
\caption{Review criteria for retail grids. The Quality Critic can reject a grid under any of the four criteria marked as enforced.}
\label{tab:critic-dims}
\begin{tabularx}{\linewidth}{@{}>{\raggedright\arraybackslash}p{3.1cm}l>{\raggedright\arraybackslash}p{4.6cm}>{\raggedright\arraybackslash}X@{}}
\toprule
Tier / criterion & Retail check & Definition & Example defect \\
\midrule
\multicolumn{4}{@{}l}{\emph{Tier 1: Essential ad requirements}} \\
Information accuracy & \textbf{\texttt{A} (Enforced)} & Prices, specifications, product names, offers and logos match the advertiser's records. & The label reads ``425\,mL'' but the product record specifies ``325\,mL''. \\
Layout quality & Deferred & The grid follows category conventions and avoids overlapping text and wasted space. & A banner obscures the product or leaves the layout unbalanced. \\
Content relevance & Deferred & All nine panels relate to the product and the theme of the ad. & Several panels depict an unrelated product category. \\
Content compliance & \textbf{\texttt{C} (Enforced)} & No unauthorised celebrity likenesses, absolute or medical claims, outdated holiday copy or counterfeit marks. & A fabricated ``100\% cure'' claim or unauthorised celebrity portrait. \\
\midrule
\multicolumn{4}{@{}l}{\emph{Tier 2: Visual quality}} \\
Clarity & Deferred$^\dagger$ & Blur, noise or low resolution does not obscure key details. & The product or headline is too blurred to recognise. \\
Product \& interaction consistency & \textbf{\texttt{G} (Enforced)} & Product shape, colour, packaging, branding, text, parts and use match the references. & A dark square foundation bottle appears as a pale, slim cylinder in panel~3. \\
Non-product visual integrity & \textbf{\texttt{H} (Enforced)} & Hands, limbs, faces, props and overlaid headlines show no major structural defects. & A model has six fingers on one hand or the headline is garbled. \\
Style adaptation & Deferred & The visual style suits a retail ad. & A cartoon style clashes with the retail setting. \\
\midrule
\multicolumn{4}{@{}l}{\emph{Tier 3: Marketing effectiveness (assessed by the planner and CTR reward model)}} \\
Attractiveness & Deferred & The ad draws and holds the viewer's attention. & Flat lighting and weak visual hierarchy fail to highlight the product. \\
Call to action & Deferred & The offer and call to action are persuasive. & A promotional panel lacks a clear offer or call to action. \\
\bottomrule
\end{tabularx}
\vspace{1mm}
{\raggedright\scriptsize $^\dagger$If severe blur makes the product or key copy unrecognisable, the Critic rejects the grid under criterion \texttt{H}.\par}
\end{table}

\Needspace{16\baselineskip}
\paragraph{Evaluation sets and error counts.}
In the 200-grid retail benchmark, reviewers identified 72 grids
with product or interaction errors, nine with inaccurate information
and two with other visual defects. A grid can have several defects.
The set contains no compliance violations, so it cannot establish
recall for criterion~\texttt{C}.

Table~\ref{tab:critic-extra} reports results on the 200-grid retail
benchmark, a 240-grid combined set that adds 40 logo-fidelity cases,
and an independent 48-grid retail holdout. On the holdout, the Critic
identified 19 of the 21 grids that reviewers rejected and accepted 23 of
the 27 that passed review. The area under the receiver operating
characteristic curve was 0.912. Panel localisation F1 was 80.2\%,
measured separately from grid rejection F1.

\begin{table}[!htbp]
\centering\small
\caption{Quality Critic decisions by evaluation set. Rejection is
the positive class. TP and TN count correct rejections and
acceptances. FP and FN count false rejections and missed defects.
The combined set extends the 200-grid retail benchmark with 40
additional logo-fidelity grids.}
\label{tab:critic-extra}
\begin{tabular*}{\linewidth}{@{\extracolsep{\fill}}lrrrrrrr@{}}
\toprule
Set & Grids & TP & FP & FN & TN & Accuracy & Reject F1 \\
\midrule
Retail & 200 & 52 & 12 & 23 & 113 & 82.5\% & 74.8\% \\
Combined & 240 & 67 & 13 & 32 & 128 & 81.3\% & 74.9\% \\
\midrule
Retail holdout & 48 & 19 & 4 & 2 & 23 & 87.5\% & 86.4\% \\
\bottomrule
\end{tabular*}
\end{table}

\paragraph{Reference layout ablation.}
In an earlier SFT ablation of the reference-image layout
(Section~\ref{sec:critic}), placing each reference beside the first
panel that cites it rather than in a flat sequence raised rejection F1
on the 200-grid retail benchmark from 71.3\% to 76.1\% (accuracy from
79.5\% to 83.0\%), reducing false rejections from 17 to 13 and missed
rejections from 24 to 21. On an expanded 340-grid combined retail set,
rejection F1 rose from 71.9\% to 73.6\%.
\FloatBarrier
\Needspace{15\baselineskip}
\section{CTR Reward Model Training and Evaluation}
\label{app:reward}
This appendix provides the dataset filters, joint training objective,
Jeffreys uncertainty weighting and cross-industry evaluation breakdown
for the unified CTR reward model in Sections~\ref{sec:reward}
and~\ref{sec:exp-reward}.

\paragraph{Training data.}
For pointwise pre-training, we removed duplicate ads, checked the
recorded CTRs and required at least 1,000 impressions per ad. This
left 6.462 million ads. For post-training, we lowered the threshold to
100 impressions across e-commerce, gaming and lead generation.
Of the 3.759 million ads in this stage, 37.4\% had 100--999 impressions.
Grouping by advertiser and product yielded 2.238 million groups of
one to four ads, from which we formed 2.288 million pairs. At both
stages, we excluded any ad whose creative ID appeared in the held-out
set.

\paragraph{Objective.}
Given $G_i$ and its request metadata $P_0$, a linear head on
\rewardbackbone{} outputs the score $s_i$ for ad $i$ (Section~\ref{sec:reward}).
We retain only ads with positive observed clicks ($\mathrm{CTR}_i>0$) so
that the regression target $\ell_i=\ln(100\cdot\mathrm{CTR}_i)$ is well
defined; zero-click ads are excluded. Let $\mathcal D$ denote all ads in
a batch and $\mathcal G$ the set of groups in that batch with at least
two ads. The full training objective combines Smooth-L1 regression
($\beta=1$)~\citep{huber1964robust} with soft-label Bradley--Terry
ranking~\citep{bradley1952rank} in the loss
\begin{equation}
\label{eq:reward-loss}
\mathcal{L}_{R}
= \underbrace{\frac{1}{|\mathcal{D}|}\sum_{i\in\mathcal{D}}
    w_{i}^{\mathrm{reg}}\,\mathrm{SmoothL1}(s_{i}-\ell_{i})}_{\mathcal{L}_{\mathrm{reg}}}
+ \underbrace{\frac{1}{|\mathcal{G}|}\sum_{g\in\mathcal{G}}
    \frac{1}{\binom{|g|}{2}}
    \sum_{\substack{i,j\in g\\ i<j}}
    w_{ij}^{\mathrm{rank}}\,\mathrm{BCE}\!\bigl(\sigma(s_{i}-s_{j}),\, q_{ij}\bigr)}_{\mathcal{L}_{\mathrm{rank}}},
\end{equation}
where $q_{ij}=\sigma(\ell_i-\ell_j)$ is the soft preference target and
$\mathrm{BCE}$ denotes binary cross-entropy. For a single pair, a hard
binary label rewards ever larger score gaps in the preferred direction.
The soft target gives a finite optimum at $s_i-s_j=\ell_i-\ell_j$,
consistent with the regression targets. Groups containing a single ad
contribute only to regression. If no group in a batch contains a pair,
we omit the ranking loss.

\paragraph{Training stages and sample weights.}
During pre-training, we optimise only $\mathcal{L}_{\mathrm{reg}}$ with
uniform weights $w_i^{\mathrm{reg}}=1$. During post-training, we optimise
both terms in~\eqref{eq:reward-loss}. We downweight ads and pairs for
which the observed CTRs provide imprecise estimates of log CTR.

For ad $i$ with $k_i$ clicks in $n_i$ impressions and click probability
$p_i$, we assume $k_i \mid p_i \sim \mathrm{Binomial}(n_i,p_i)$.
The Jeffreys prior $\mathrm{Beta}(0.5,0.5)$~\citep{jeffreys1946invariant}
gives the posterior
\begin{equation}
\label{eq:reward-posterior}
p(p_i \mid k_i, n_i)
\propto p_i^{k_i}(1-p_i)^{n_i-k_i} \cdot p_i^{-0.5}(1-p_i)^{-0.5}
\;\Longrightarrow\;
p_i \mid k_i, n_i \sim \mathrm{Beta}(k_i+0.5,\, n_i-k_i+0.5).
\end{equation}
The posterior variance of $\ln(100\,p_i)$ equals that of $\ln p_i$,
as the two differ by a constant. Using the trigamma function $\psi_1$,
we compute the variance $u_i^2$ and the corresponding regression and
ranking weights
\begin{equation}
\label{eq:reward-uncertainty}
u_{i}^{2} = \psi_{1}(k_{i}+0.5) - \psi_{1}(n_{i}+1), \qquad
w_{i}^{\mathrm{reg}} = \min\!\left(1,\;\frac{a_{s}}{u_{i}}\right), \qquad
w_{ij}^{\mathrm{rank}} = \min\!\left(1,\;\frac{\kappa_{t}}{\sqrt{u_{i}^{2}+u_{j}^{2}}}\right),
\end{equation}
where $a_s$ and $\kappa_t$ are thresholds set separately for each
stratum. An ad receives full weight if $u_i\le a_s$, and a pair receives
full weight if $\sqrt{u_i^2+u_j^2}\le\kappa_t$. Above each threshold,
the weight decreases in inverse proportion to the uncertainty.

\paragraph{Comparison across industries.}
We evaluated a single checkpoint of the unified CTR reward model
against the best checkpoint selected separately for each industry
(Table~\ref{tab:reward-vertical}). The unified model was 5.84\,pp
more accurate in e-commerce (WeChat Shop and general retail) and 0.70\,pp and 2.30\,pp less accurate
in gaming and lead generation, respectively. Across all 12,462 pairs,
its accuracy was 0.31\,pp below the weighted average of the three
specialists.
\begin{table}[htbp]
\centering
\small
\setlength{\tabcolsep}{5pt}
\caption{Strict pairwise accuracy on held-out nine-grid ads from
WeChat Moments. Tied predictions count as errors. $\Delta$ is the
accuracy of the unified model minus that of the industry specialist.}
\label{tab:reward-vertical}
\begin{threeparttable}
\begin{tabular}{lrccc}
\toprule
Industry & Pairs & Best specialist & Unified model & $\Delta$ \\
\midrule
Overall & 12{,}462 & \SI{67.72}{\percent}\tnote{$\dagger$} & \textbf{\SI[detect-weight=true]{67.41}{\percent}} & $-0.31$\,pp \\
E-commerce & 1{,}697 & \SI{66.94}{\percent} & \textbf{\SI[detect-weight=true]{72.78}{\percent}} & $+5.84$\,pp \\
Gaming & 6{,}889 & \SI{64.80}{\percent} & \SI{64.10}{\percent} & $-0.70$\,pp \\
Lead generation & 3{,}876 & \SI{73.25}{\percent} & \SI{70.95}{\percent} & $-2.30$\,pp \\
\bottomrule
\end{tabular}
\begin{tablenotes}\footnotesize
\item[$\dagger$] Mean accuracy of the three industry specialists,
weighted by the number of held-out pairs in each industry.
\end{tablenotes}
\end{threeparttable}
\end{table}

\paragraph{Accuracy by score gap.}
For Figure~\ref{fig:reward-margin} in Section~\ref{sec:exp-reward},
we divided the held-out pairs into quartiles by absolute score gap
$|\Delta s|$. At cut-offs of 0.141,
0.305 and 0.566, accuracy rose from 52.79\% in the lowest quartile
to 61.06\%, 70.12\% and 85.60\% in successive quartiles. Accuracy
also rose across quartiles within each industry.

For the 1,245 pairs with $|\Delta s|>0.9375$, accuracy reached
90.04\% overall, 98.89\% in e-commerce, 87.60\% in gaming and
92.59\% in lead generation. The same unified model and tie threshold
($|\Delta s|>0.9375$) are used across all system and planner
comparisons in Sections~\ref{sec:exp-e2e} and~\ref{sec:exp-training}.
\FloatBarrier
\Needspace{14\baselineskip}
\section{Visual Memory and Rule Internalisation}
\label{app:memory}

Visual design rules distilled from delivery logs can be stored in a
visual memory for inference-time retrieval or internalised into the
planner during training. We evaluated these two uses on different
product sets and against different baselines, and report both studies
separately from the planner comparison in
Section~\ref{sec:exp-training}.

\paragraph{Visual memory retrieval at inference time.}
The planner may overlook broad instructions such as avoiding clutter
or varying camera angles in a long prompt. We distil more specific
visual rules by comparing historical ads for the same product at the
same price but with different CTRs, and store them in a visual memory.
For each request, the planner retrieves relevant rules from memory,
resolves conflicts and applies them to individual plan fields,
including layout and text overlays. Against the optimised diversity
baseline, the planner with visual memory retrieval achieved a net win
rate of 53.1\% and improved the Critic pass rate by 5.5\,pp.

\paragraph{Rule internalisation through reinforcement learning.}
Some methods supply the same retrieved context to every rollout in a
group~\citep{xia2026skillrl}. Others vary the rules without controlling
how often each rule appears~\citep{zhu2026trackrl}. In ad generation,
even a fixed image generator can produce different renderings of the
same plan, making it difficult to attribute a change in reward to a
particular rule. For each product, we balance the number of rollouts
with and without each rule. We use both Critic verdicts and CTR rewards
to estimate the contribution of each rule and train the planner to
internalise effective rules so it applies them without explicit
prompts. Against the production baseline, the trained planner achieved
a net win rate of 9.7\% and improved the Critic pass rate by 1.3\,pp.

\end{document}